\documentclass{article} % For LaTeX2e
\usepackage{iclr2027_conference,times}
\usepackage{graphicx}
\usepackage{booktabs} 
\usepackage{xspace}
\usepackage{tikz}
\usepackage{verbatim}
\usepackage{tabularx}
\usetikzlibrary{positioning,arrows.meta}
\usepackage{amsmath,amsfonts,bm}

\def\eqref#1{equation~\ref{#1}}
\def\1{\bm{1}}

\DeclareMathAlphabet{\mathsfit}{\encodingdefault}{\sfdefault}{m}{sl}
\SetMathAlphabet{\mathsfit}{bold}{\encodingdefault}{\sfdefault}{bx}{n}

\usepackage{hyperref}
\usepackage{url}
\usepackage{multirow}
\usepackage{float}

\definecolor{axisred}{HTML}{C84E40}
\definecolor{axisgreen}{HTML}{147D74}
\definecolor{axisblue}{HTML}{2B5B8A}
\newcommand{\method}{HeadAxis\xspace}
\newcommand{\methodsc}{\textsc{HeadAxis}\xspace}

\newcommand{\code}[1]{\texttt{\small #1}}
\hypersetup{hidelinks}

\title{Detecting Contextual Hallucinations by Pooling and Probing Attention-Head Outputs}

\author{%
\textbf{Steffen Castle}$^{1}$\thanks{Correspondence to: Steffen Castle (\texttt{steffen.castle@dfki.de}).} \quad
\textbf{Maximilian Dustin Nasert}$^{2}$ \quad
\textbf{Christopher Ebert}$^{3}$ \\
\textbf{Leonhard Hennig}$^{1}$ \quad
\textbf{Sebastian M\"oller}$^{2}$ \quad
\textbf{Nils Feldhus}$^{4}$ \\[4pt]
$^{1}$\,German Research Center for Artificial Intelligence (DFKI) \\
$^{2}$\,Technische Universit\"at Berlin \\
$^{3}$\,Martin-Luther-Universit\"at Halle-Wittenberg \\
$^{4}$\,CLCG, University of Groningen
}

\iclrfinalcopy
\begin{document}

\maketitle

\begin{abstract}
Retrieval-augmented language models can produce claims that are unsupported by their supplied context, motivating methods for detecting contextual hallucinations. Prior work has shown that truthfulness and hallucination can be predicted from internal model representations, suggesting that these failures leave detectable signatures within the model. Building on linear probing methods for truthfulness, we pool each attention head's current-value contributions across generated positions into a response-level representation and train a linear probe to learn a hallucination-discriminating axis. Across multiple RAG hallucination benchmarks and model families, \methodsc consistently matches or exceeds strong white-box hallucination detectors. Analysis shows that the axes capture a hallucination signal that generalizes across datasets and can be decomposed across response tokens without additional supervision, while ablations show that the representation is robust across alternative design choices.
\end{abstract}

\section{Introduction} 

Retrieval-augmented generation (RAG) seeks to improve the reliability of language-model outputs by grounding generation in external evidence~\citep{lewis2021retrieval,shuster-etal-2021-retrieval-augmentation}. Yet access to relevant evidence does not guarantee that a model will use it faithfully: RAG systems can still produce claims that are unsupported by or contradictory to the supplied context~\citep{niu-etal-2024-ragtruth,chuang-etal-2024-lookback}. Detecting these contextual hallucinations therefore remains important even when the appropriate evidence has already been retrieved. 

A growing body of work suggests that hallucination-related information is present in model internals, including attention patterns~\citep{chuang-etal-2024-lookback}, attention-head activations~\citep{ho2025novo} and feed-forward activations~\citep{sun2025redeep}. One way to extract this information is through activation probing. \citet{li2023iti} use linear probes on individual attention heads to identify representations associated with truthfulness, while \citet{ch-wang-etal-2024-androids} use linear probes over hidden states to detect contextual hallucinations.

Building on these approaches, we ask whether contextual hallucination can be detected from response-level representations of individual attention heads. We fit linear probes to representations constructed from the value spaces of attention heads to learn a hallucination-discriminating axis and combine the resulting scores. Across multiple RAG hallucination benchmarks and model families, \methodsc matches or exceeds existing hallucination detectors. We further analyze the detector to understand which representation choices drive its performance, how individual response positions contribute to its predictions, and how well it transfers to unseen datasets. Our contributions are:

\begin{itemize}
    \item We show that naively averaging head outputs over a response is worse than not pooling, identify why, and construct a response-level representation that fixes it.
    \item We train headwise linear probes on these representations and combine their scores into a lightweight response-level hallucination detector requiring only a single forward pass.
    \item We evaluate \methodsc against existing hallucination detectors across multiple RAG benchmarks and model families, where it consistently achieves strong performance.
    \item We analyze our detector through representation ablations and within-response attribution, show that it transfers to unseen datasets without retraining, and find that the same representation also improves truthfulness detection on TruthfulQA.
\end{itemize}

\begin{figure} \centering \includegraphics[width=\textwidth]{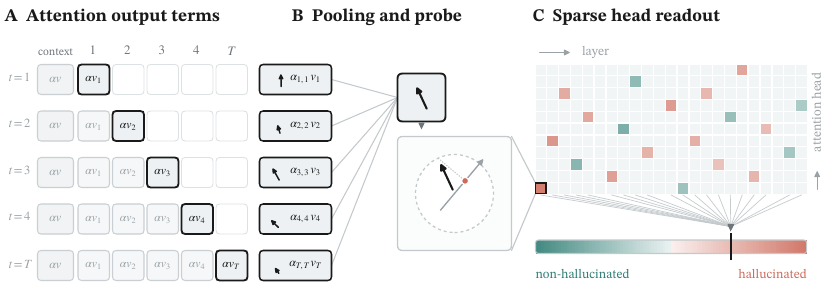} 
\caption{Overview of \methodsc. We construct response-level representations from attention-head value contributions, fit a linear probe to each head, and combine the resulting scores for contextual hallucination detection.}
\label{fig:overview} 
\end{figure}
\section{Background and Related Work}

Hallucination detectors can broadly be divided into black-box methods, which operate on model inputs and outputs, and white-box methods, which use internal model representations. We focus on white-box detectors and on work using linear probes to study truthfulness and hallucination.

\paragraph{Truthfulness probing and steering.}
Several studies show that truthfulness can be decoded from internal model representations using simple classifiers. SAPLMA~\citep{azaria-mitchell-2023-internal} trains classifiers on hidden activations to distinguish true from false statements, while \citet{burger2024truth} study how well truth-related representations generalize across datasets and model settings. \citet{marks2024the} identify linear structure separating representations of true and false statements and use class-conditional mean differences to define truth directions. Inference-Time Intervention~\citep{li2023iti} applies linear probing at the level of individual attention heads and uses the highest-performing heads for truthfulness steering. Concurrent work on HalluTracer~\citep{guo2026hallutracerpredecodingtruthfulnessprediction} instead aggregates truthfulness signals across model depth. These results motivate our use of simple linear probes over internal representations.

\paragraph{Hallucination signals in internal representations.}
\citet{ch-wang-etal-2024-androids} train linear probes on transformer sublayer states for token- and response-level hallucination detection in grounded generation, showing that hallucination can be detected directly from internal states. INSIDE~\citep{chen2024insidellmsinternalstates} measures consistency across sampled hidden-state representations, while Semantic Entropy Probes~\citep{kossen2024semanticentropyprobesrobust} predict semantic uncertainty from the hidden states of a single generation. HIDE~\citep{chatterjee2025hideseekdetectinghallucinations} measures the dependence between representations of the supplied context and generated response, and ICR Probe~\citep{zhang-etal-2025-icr} tracks how hallucination-related information changes across layers. Concurrent work on CORTEX~\citep{furumai2026cortextokenlevelhallucinationdetection} detects token-level RAG hallucinations by comparing internal representations with and without retrieved context. Together, these methods show that contextual hallucination is reflected in internal model representations at both response and token level.

\paragraph{Attention and component-level detectors.}
Other methods use signals from more specific transformer components. Lookback Lens~\citep{chuang-etal-2024-lookback} uses per-head ratios between attention to the supplied context and attention to previously generated tokens. NoVo~\citep{ho2025novo} uses the norms of selected attention-head outputs, while ReDeEP~\citep{sun2025redeep} combines retrieval-oriented attention signals with feed-forward components associated with parametric knowledge. TPA~\citep{lu-etal-2026-tpa} attributes next-token probability to different information sources. These methods show that hallucination-related signals can be traced to individual transformer components rather than only to the full hidden state.
\section{From Truthfulness Probing to Response-Level Faithfulness}

\citet{li2023iti} train linear probes on attention-head activations at the terminal generated-token position to identify heads whose representations distinguish truthful from false answers. They rank heads by validation probe accuracy and use the highest-performing heads for interventions that steer generation toward truthfulness. Our goal is related but distinct: rather than using probe performance to identify heads for intervention, we use the information encoded in individual heads for response-level detection. In particular, we consider contextual hallucination detection, where the objective is to determine whether a generated response is supported by its supplied context.

Although ITI was not introduced as a hallucination detector, its terminal-head representation provides a strong starting point. As Table~\ref{tab:main} shows, linear probes on terminal attention-head activations are competitive with dedicated white-box hallucination detectors. However, unlike the shorter truthful statements considered by ITI, RAG responses are typically longer and contain multiple claims, so evidence of hallucination may arise well before the final response position. A single terminal activation may therefore provide an incomplete representation of the response for this task.

Related work by \citet{ch-wang-etal-2024-androids} shows that probes over feed-forward and self-attention output states can detect hallucinations in grounded generation, including response-level probes that use attention pooling across the generated response. This motivates moving from terminal head representations to response-level representations while retaining the ability to probe individual attention heads.

Building on these findings, \method{} constructs a response-level representation within each attention head and learns a linear hallucination direction from it. Rather than relying on a single terminal activation, the representation aggregates information across the generated response, allowing evidence from earlier positions to contribute directly to response-level detection.

\subsection{Attention Head Outputs}

For a given attention head, let $v_j$ denote its value vector at sequence position $j$ and $\alpha_{t,j}$ the attention weight from position $t$ to position $j$. Let $s$ denote the position of the first generated token and $T$ the position
of the final state used to predict a generated token. For any generated position $t\in\{s,\ldots,T\}$, let $o_t$ denote the head's pre-output-projection activation. Each head's output can be decomposed into prompt and generated contributions:
\begin{equation}
o_t
=
\underbrace{
\sum_{p=1}^{s-1}\alpha_{t,p}v_p
}_{\text{prompt values}}
+
\underbrace{
\sum_{g=s}^{t}\alpha_{t,g}v_g
}_{\text{generated values}},
\label{eq:valuesum}
\end{equation}
where $p$ indexes prompt positions and $g$ indexes generated positions.

The head's contribution to the residual stream is $W_O^{(h)}o_t$, where $W_O^{(h)}$ denotes the block of the attention output projection corresponding to head $h$. \citeauthor{li2023iti} probe the complete head activation at the terminal generated-token position. Consequently, the representation supplied to their probe contains both prompt and generated value vectors, weighted according to the attention distribution of the terminal query. This is suitable for identifying informative heads, but for response-level detection we instead seek to aggregate information represented throughout generation.

\subsection{Pooling Head Outputs}
\label{sec:hallucination-axis}

A natural way to incorporate all response positions is to average the attention-head activations across generated positions. Let $n = T - s + 1$ denote the number of positions from $s$ to $T$. Rearranging this average reveals two properties of naive output pooling:
\begin{equation}
\bar o
=
\frac{1}{n}\sum_{t=s}^{T}o_t
=
\frac{1}{n}
\left[
\underbrace{
\sum_{p=1}^{s-1}
\left(\sum_{t=s}^{T}\alpha_{t,p}\right)v_p
}_{\text{prompt values}}
+
\underbrace{
\sum_{g=s}^{T}
\left(\sum_{t=g}^{T}\alpha_{t,g}\right)v_g
}_{\text{generated values}}
\right].
\label{ecomp}
\end{equation}

First, the pooled representation directly incorporates prompt value vectors. Since our objective is to detect a state associated with the generated response, we remove these direct prompt contributions. This does not make the representation independent of the prompt: generated-position representations remain conditioned on the preceding context.

Second, each generated value $v_g$ can contribute to every subsequent head activation. Its effective weight therefore accumulates attention across positions $g,\ldots,T$, giving earlier generated values more opportunities to influence the pooled representation simply because they occur earlier in the response.

We remove both effects by retaining only each generated token's current-position contribution, $\alpha_{g,g}v_g$, and averaging these contributions across the response:
\begin{equation}
r
=
\frac{1}{n}\sum_{g=s}^{T}\alpha_{g,g}v_g.
\label{eq:va_pooled}
\end{equation}

This representation excludes direct prompt-value contributions and includes each value vector from $s$ to $T$ exactly once, weighted by its contribution to the head activation at its own position. Empirically, this weighting performs best among the pooling schemes we evaluate on the training set; see Appendix~\ref{app:weight} for a post-hoc analysis. We use value space because $\alpha_{g,g}v_g$ is the natural per-token term in the decomposition of Eq.~\ref{eq:valuesum}; Section~\ref{sec:analysis} compares alternative projections.

\subsection{Directional Response Representations}

For each head $h$, we normalize the pooled vector to obtain one directional representation per response:
\begin{equation}
q_h=\frac{r_h}{\|r_h\|_2}.
\label{eq:va_norm}
\end{equation}

The order of operations is important: normalizing each current-position contribution separately would cancel its positive attention coefficient,
\begin{equation}
\frac{\alpha_{t,t}v_t}
{\|\alpha_{t,t}v_t\|_2}
=
\frac{v_t}{\|v_t\|_2},
\qquad \alpha_{t,t}>0.
\label{eq:va_cancel}
\end{equation}
Pooling before normalization therefore allows the relative attention weights across generated positions to affect the direction of the response representation.

\subsection{Headwise Linear Axes}

Following the linear probing approach of \citeauthor{li2023iti}, we fit an $\ell_2$-regularized binary logistic probe to each head's response representation. Let $y=1$ denote a hallucinated response and $y=0$ a faithful response. For each head $h$,
\begin{equation}
s_h=b_h+w_h^\top q_h,
\qquad
p_h(y=1\mid q_h)=\sigma(s_h).
\end{equation}

The vector $w_h$ defines the normal to a learned linear boundary separating hallucinated and faithful responses in the head representation. Its score $s_h$ measures evidence for hallucination within that head's response representation. In practice, each head's response representation is standardized featurewise using training-set statistics before fitting the probe; the exact implementation details are given in Appendix~\ref{app:valueaxis}.

\subsection{Combining Heads}

Different heads can provide complementary or redundant evidence. We combine their scores using a class-balanced sparse logistic regression:
\begin{equation}
p(y=1\mid x)
=
\sigma\left(
b+\sum_h\beta_h s_h
\right).
\end{equation}

An $\ell_1$ penalty on $\beta_h$ selects a compact subset of informative heads. Probe scores are standardized using training-set statistics before fitting the sparse reader. For clarity, this standardization is again omitted from the notation; Appendix~\ref{app:valueaxis} gives the complete fitted form and implementation details.

The method thus adapts linear truthfulness probing from a mechanism for identifying intervention heads into a response-level detector. Rather than probing a single terminal activation, it constructs each head's representation from current-position value contributions distributed throughout the generated response.

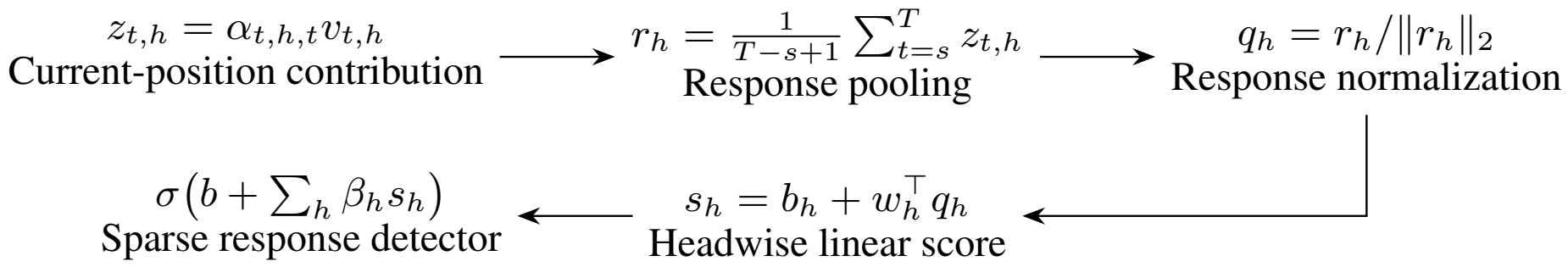
\begin{figure}[t]
\centering
\begin{tikzpicture}[
    font=\small,
    >=Stealth,
    node distance=8mm,
    every node/.style={align=center}
]

\node (state) {
    $z_{t,h}=\alpha_{t,h,t}v_{t,h}$\\
    Current-position contribution
};

\node[right=9mm of state] (pool) {
    $r_h=\frac{1}{T-s+1}\sum_{t=s}^{T}z_{t,h}$\\
    Response pooling
};

\node[right=9mm of pool] (direction) {
    $q_h=r_h/\|r_h\|_2$\\
    Response normalization
};

\draw[->,line width=.45pt] (state) -- (pool);
\draw[->,line width=.45pt] (pool) -- (direction);

\node[below=3mm of pool] (probe) {
    $s_h=b_h+w_h^\top q_h$\\
    Headwise linear score
};

\draw[->,line width=.45pt]
    (direction.south) |- (probe.east);

\node[left=9mm of probe] (reader) {
    $\sigma\!\left(b+\sum_h\beta_h s_h\right)$\\
    Sparse response detector
};

\draw[->,line width=.45pt] (probe) -- (reader);

\end{tikzpicture}
\caption{
\method construction. Current-position value contributions are pooled across the generated response and then normalized. A linear probe scores each head's response representation, and a sparse logistic readout combines the scores. 
}
\label{fig:representation}
\end{figure}
\section{Experimental Setup}
\label{sec:experimental-setup}

\paragraph{Datasets and models.}
We evaluate contextual hallucination detection across three model families: LLaMA-2-7B, Mistral-7B, and Qwen3-4B. When possible, we evaluate a model on responses that it generated itself. RAGTruth~\citep{niu-etal-2024-ragtruth} and RAGognize~\citep{ridder2026ragognizerhallucinationawarefinetuningdetection} contain responses generated by LLaMA-2-7B and Mistral-7B, allowing these models to be evaluated on their own generations. For Qwen3-4B, which is not a response generator in these datasets, we use the LLaMA-2-7B responses and extract Qwen3-4B activations by teacher forcing.

For RAGBench~\citep{friel2025ragbench} and HDM-Bench~\citep{paudel2025hallucinothallucinationdetectioncontext}, the supplied responses are treated as externally generated for all three evaluated models, and activations are therefore extracted by teacher forcing each context--response pair through the model. 

We evaluate on the provided test split of each dataset where available. For HDM-Context, which does not provide a conventional train/test split, we use 5-fold cross-validation over the whole dataset. Exact sample counts for all evaluation splits and label distributions as well as details on dataset selection and processing are provided in Appendix~\ref{app:protocol}.

\paragraph{Baselines.}

We compare \method with ReDeEP~\citep{sun2025redeep}, NoVo~\citep{ho2025novo}, TPA~\citep{lu-etal-2026-tpa}, TSV~\citep{park2025steer}, Lookback Lens~\citep{chuang-etal-2024-lookback}, SAPLMA~\citep{azaria-mitchell-2023-internal}, RAGLens~\citep{xiong2026toward}, ITI~\citep{li2023iti}, and PoolingE~\citep{ch-wang-etal-2024-androids}. All methods are evaluated on the same fixed response sets and evaluation partitions. We use the authors' implementations and configurations when available and otherwise reproduce the published method. 

Because ITI was introduced for intervention rather than response-level hallucination detection, we define a detector adaptation, which we denote \emph{ITI-Detect}. Following its original representation, ITI-Detect trains one linear probe per head on the terminal pre-$W_O$ attention-head activation, selects the 48 heads with the strongest validation performance, standardizes their probe scores, and combines them with equal weights. Baseline-specific adaptations are detailed in Appendix~\ref{app:baselines}. 

We separately evaluate two additional baselines in the appendix: RAGognizer~\citep{ridder2026ragognizerhallucinationawarefinetuningdetection} in Appendix~\ref{app:ragognizer} and MiniCheck~\citep{tang-etal-2024-minicheck} in Appendix~\ref{app:minicheck}. RAGognizer jointly fine-tunes the language model together with a hallucination-detection head, so we report it separately from the white-box baselines. MiniCheck is a black-box verifier that operates on the supplied context and generated response, and we include it as a separate black-box comparison.

\method{} pools current-position value contributions across the response, normalizes the resulting representation for each head, and fits an $\ell_2$-regularized logistic probe to every layer--head pair. The head scores are then combined with a class-balanced $\ell_1$-regularized logistic classifier. To fit this classifier without reusing in-sample probe scores, we generate grouped out-of-fold scores: within each fold, the response representations are standardized and the headwise probes are fitted on the remaining training data, then applied to the held-out examples. The resulting out-of-fold head scores are standardized using training-derived statistics and used to fit the final classifier. For evaluation, the representation standardization and headwise probes are refitted on the full training set; test examples are excluded from all fitting and model-selection steps. Full implementation details and hyperparameters are provided in Appendix~\ref{app:valueaxis}. We additionally release the source code.\footnote{\url{https://github.com/DFKI-NLP/headaxis}}

\paragraph{Metrics and statistical testing.}
We report AUROC and AUPRC separately for each model--dataset combination. Differences between \method and the strongest baseline are evaluated for significance using paired bootstrap tests in Appendix~\ref{app:significance}. 
\section{Results}
\label{sec:results}

\providecommand{\metricpair}[2]{#1\hspace{3pt}#2}
\renewcommand{\metricpair}[2]{#1\hspace{3pt}#2}
\newcommand{\sig}[1]{%
  \makebox[0pt][l]{\hspace{.5pt}\raisebox{.45ex}{\tiny #1}}%
}

\begin{table*}[t]
\centering
\small
\setlength{\tabcolsep}{2pt}

\begin{tabular*}{\textwidth}{@{\extracolsep{\fill}}lcccccc@{}}
\toprule
& \multicolumn{3}{c}{RAGTruth} & \multicolumn{3}{c}{RAGognize} \\
\cmidrule(lr){2-4}\cmidrule(l){5-7}
& LLaMA-2-7B & Mistral-7B & Qwen3-4B
& LLaMA-2-7B & Mistral-7B & Qwen3-4B \\
\midrule
ReDeEP (\citeauthor{sun2025redeep})
& \metricpair{.736}{.706}
& \metricpair{.805}{.828}
& \metricpair{.740}{.740}
& \metricpair{.667}{.689}
& \metricpair{.608}{.415}
& \metricpair{.707}{.728} \\

NoVo (\citeauthor{ho2025novo})
& \metricpair{.753}{.755}
& \metricpair{.834}{.848}
& \metricpair{.772}{.807}
& \metricpair{.737}{.762}
& \metricpair{.820}{.683}
& \metricpair{.892}{.913} \\

TPA (\citeauthor{lu-etal-2026-tpa})
& \metricpair{.782}{.783}
& \metricpair{.853}{.874}
& \metricpair{.779}{.799}
& \metricpair{.737}{.766}
& \metricpair{.770}{.601}
& \metricpair{.831}{.853} \\

TSV (\citeauthor{park2025steer})
& \metricpair{.706}{.741}
& \metricpair{.795}{.800}
& \metricpair{.701}{.680}
& \metricpair{.647}{.681}
& \metricpair{.606}{.397}
& \metricpair{.735}{.737} \\

Lookback Lens (\citeauthor{chuang-etal-2024-lookback})
& \metricpair{.813}{.824}
& \metricpair{.886}{\underline{.894}}
& \metricpair{.833}{.847}
& \metricpair{.836}{.872}
& \metricpair{.860}{.778}
& \metricpair{.909}{.929} \\

RAGLens (\citeauthor{xiong2026toward})
& \metricpair{\underline{.828}}{\underline{.846}}
& \metricpair{.864}{.889}
& \metricpair{.841}{\underline{.860}}
& \metricpair{\underline{.852}}{\underline{.876}}
& \metricpair{.865}{.766}
& \metricpair{\underline{.931}}{\underline{.949}} \\

\midrule
\multicolumn{7}{l}{\textit{Activation probing}} \\

SAPLMA (\citeauthor{azaria-mitchell-2023-internal})
& \metricpair{.770}{.791}
& \metricpair{.851}{.866}
& \metricpair{.796}{.808}
& \metricpair{.785}{.811}
& \metricpair{\underline{.880}}{\underline{.800}}
& \metricpair{.915}{.937} \\

ITI-Detect (\citeauthor{li2023iti})
& \metricpair{.793}{.814}
& \metricpair{.882}{.888}
& \metricpair{.834}{.852}
& \metricpair{.808}{.833}
& \metricpair{.869}{.774}
& \metricpair{.929}{.946} \\

PoolingE (\citeauthor{ch-wang-etal-2024-androids})
& \metricpair{.821}{.806}
& \metricpair{\underline{.888}}{.885}
& \metricpair{\underline{.850}}{.836}
& \metricpair{.829}{.846}
& \metricpair{.814}{.740}
& \metricpair{.931}{.942} \\

\methodsc (Ours)
& \metricpair{\textbf{.841}}{\textbf{.850}}
& \metricpair{\textbf{.906}}{\textbf{.907}}
& \metricpair{\textbf{.856}}{\textbf{.873}}
& \metricpair{\textbf{.869}\rlap{$^{*}$}}{\textbf{.898}\rlap{$^{*}$}}
& \metricpair{\textbf{.890}}{\textbf{.825}}
& \metricpair{\textbf{.946}\rlap{$^{*}$}}{\textbf{.959}\rlap{$^{*}$}} \\
\bottomrule
\end{tabular*}

\vspace{3pt}

\begin{tabular*}{\textwidth}{@{\extracolsep{\fill}}lcccccc@{}}
& \multicolumn{3}{c}{RAGBench} & \multicolumn{3}{c}{HDM-Context} \\
\cmidrule(lr){2-4}\cmidrule(l){5-7}
& LLaMA-2-7B & Mistral-7B & Qwen3-4B
& LLaMA-2-7B & Mistral-7B & Qwen3-4B \\
\midrule
ReDeEP (\citeauthor{sun2025redeep})
& \metricpair{.523}{.154}
& \metricpair{.527}{.147}
& \metricpair{.533}{.155}
& \metricpair{.747}{.868}
& \metricpair{.700}{.856}
& \metricpair{.730}{.874} \\

NoVo (\citeauthor{ho2025novo})
& \metricpair{.740}{.340}
& \metricpair{.737}{.315}
& \metricpair{.818}{.426}
& \metricpair{.851}{.938}
& \metricpair{.845}{.928}
& \metricpair{.885}{.950} \\

TPA (\citeauthor{lu-etal-2026-tpa})
& \metricpair{.734}{.364}
& \metricpair{.753}{.385}
& \metricpair{.765}{.376}
& \metricpair{.843}{.930}
& \metricpair{.844}{.937}
& \metricpair{.838}{.931} \\

TSV (\citeauthor{park2025steer})
& \metricpair{.652}{.232}
& \metricpair{.650}{.227}
& \metricpair{.738}{.273}
& \metricpair{.709}{.869}
& \metricpair{.720}{.866}
& \metricpair{.729}{.859} \\

Lookback Lens (\citeauthor{chuang-etal-2024-lookback})
& \metricpair{.791}{\underline{.442}}
& \metricpair{.788}{.440}
& \metricpair{.828}{.493}
& \metricpair{.866}{.938}
& \metricpair{.863}{.941}
& \metricpair{.880}{.949} \\

RAGLens (\citeauthor{xiong2026toward})
& \metricpair{.785}{.436}
& \metricpair{.782}{.430}
& \metricpair{.848}{.502}
& \metricpair{\underline{.877}}{\textbf{.953}}
& \metricpair{.869}{.946}
& \metricpair{.884}{.951} \\

\midrule
\multicolumn{7}{l}{\textit{Activation probing}} \\

SAPLMA (\citeauthor{azaria-mitchell-2023-internal})
& \metricpair{.759}{.369}
& \metricpair{.778}{.396}
& \metricpair{.846}{.468}
& \metricpair{.870}{.947}
& \metricpair{.852}{.940}
& \metricpair{.885}{.953} \\

ITI-Detect (\citeauthor{li2023iti})
& \metricpair{\underline{.801}}{.430}
& \metricpair{\underline{.803}}{\underline{.441}}
& \metricpair{\underline{.853}}{\underline{.514}}
& \metricpair{.877}{.950}
& \metricpair{\underline{.878}}{\underline{.949}}
& \metricpair{\underline{.904}}{\underline{.963}} \\

PoolingE (\citeauthor{ch-wang-etal-2024-androids})
& \metricpair{.555}{.232}
& \metricpair{.562}{.226}
& \metricpair{.652}{.358}
& \metricpair{.829}{.905}
& \metricpair{.846}{.923}
& \metricpair{.849}{.923} \\

\methodsc (Ours)
& \metricpair{\textbf{.816}\rlap{$^{*}$}}{\textbf{.485}\rlap{$^{*}$}}
& \metricpair{\textbf{.814}\rlap{$^{*}$}}{\textbf{.479}\rlap{$^{*}$}}
& \metricpair{\textbf{.868}\rlap{$^{*}$}}{\textbf{.551}\rlap{$^{*}$}}
& \metricpair{\textbf{.878}}{\underline{.952}}
& \metricpair{\textbf{.883}}{\textbf{.951}}
& \metricpair{\textbf{.906}}{\textbf{.963}} \\
\bottomrule
\end{tabular*}

\caption{Response-level hallucination detection.
\textbf{Top:} Datasets for which the model that produced each response is known; \textbf{Bottom:} datasets with responses generated by unspecified model. Columns indicate the model used for scoring; models are evaluated on their own responses when available. Qwen3-4B is always evaluated on responses generated by a different model. Each entry reports AUROC and AUPRC; higher is better. Bold and underlined values indicate the \textbf{best} and \underline{second-best} scores based on unrounded metrics. $^{*}$ marks \method{} scores that differ significantly from the second-best method ($p < 0.05$, Appendix~\ref{app:significance}).}
\label{tab:main}
\end{table*}

Table~\ref{tab:main} reports response-level hallucination detection across four datasets and three model families. \method{} achieves the highest AUROC in all 12 model--dataset settings and the highest or tied-highest AUPRC in 11 of 12.

On RAGTruth and RAGognize, \method{} achieves the highest AUROC and AUPRC for LLaMA-2-7B and Mistral-7B when each model is evaluated on its own responses. It also achieves the highest scores with Qwen3-4B, which is evaluated on LLaMA-generated responses. Across these six settings, \method{} consistently improves over both ITI-Detect and PoolingE.

On RAGBench, \method{} achieves the highest AUROC and AUPRC with all three evaluated models. On HDM-Context, \method{} achieves the highest AUROC with all three models. It also achieves the highest AUPRC with Mistral-7B, ties ITI-Detect with Qwen3-4B, and is slightly below RAGLens with LLaMA-2-7B. Overall, the detector remains effective when applied to responses produced by a different or unspecified model. Per-setting tests (Appendix~\ref{app:significance}) show significant gains after Holm correction on RAGBench and, for two models, RAGognize, but not on RAGTruth or HDM-Context; pooled over all settings, \method{} improves on every baseline ($p<.001$).

\subsection{Cross-Dataset Transfer}
\label{sec:transfer}

We evaluate whether a detector trained on one dataset transfers to unseen datasets. For each model, we fit the complete \method{} detector on the training split of RAGTruth, RAGognize, or RAGBench and apply it unchanged to the remaining datasets. All fitted components remain fixed during transfer, and target labels are used only for evaluation. HDM-Context is used only as a target because it does not provide an independent training split.

\begin{table}[h]
\centering\small
\setlength{\tabcolsep}{4pt}
\begin{tabular}{llrrrr}
\toprule
Model & Training data & RAGTruth & RAGognize & RAGBench & HDM-Context \\
\midrule
LLaMA-2-7B & RAGTruth & \textit{.840/.850} & .756/.810 & .562/.200 & .796/.915 \\
 & RAGognize & .796/.811 & \textit{.869/.898} & .743/.341 & .817/.920 \\
 & RAGBench & .742/.715 & .777/.807 & \textit{.816/.485} & .854/.938 \\
\midrule
Mistral-7B & RAGTruth & \textit{.906/.907} & .662/.504 & .525/.204 & .848/.934 \\
 & RAGognize & .753/.754 & \textit{.890/.825} & .738/.333 & .835/.927 \\
 & RAGBench & .778/.783 & .753/.599 & \textit{.814/.479} & .842/.934 \\
\midrule
Qwen3-4B & RAGTruth & \textit{.856/.873} & .893/.921 & .719/.292 & .840/.936 \\
 & RAGognize & .783/.771 & \textit{.946/.959} & .810/.402 & .879/.952 \\
 & RAGBench & .708/.686 & .897/.916 & \textit{.868/.551} & .883/.952 \\
\bottomrule
\end{tabular}

\caption{\textbf{Cross-dataset transfer.} Each cell reports AUROC/AUPRC; columns are target datasets. Italic cells are same-dataset references.}
\label{tab:transfer}
\end{table}

Table~\ref{tab:transfer} shows that the learned signal generally transfers across datasets, sometimes strongly, with a mean AUROC of .777 across the 27 cross-dataset evaluations. Transfer is particularly strong to HDM-Context. Performance nevertheless depends on the source dataset, indicating that the learned representations are not fully dataset invariant (e.g., RAGTruth to RAGBench). On average, \method{} still transfers better than four alternative detectors (Appendix~\ref{app:transfer-baselines}).

Overall, these results suggest that \method{} captures hallucination-related information that extends beyond the dataset on which the detector is trained, while still being affected by differences in task and response distributions. 

\section{Analysis and Discussion}
\label{sec:analysis}

To better understand the role of the representation, we compare the complete pre-$W_O$ attention-head output used by ITI with the current-value contribution used by \method{}, evaluated at the terminal response position, pooled across the response, or pooled across the prompt and response. All conditions use the same normalization, headwise probing methodology, and final classifier.

\begin{table}[h]
\centering
\small
\setlength{\tabcolsep}{6pt}
\begin{tabular}{lccc}
\toprule
& \multicolumn{3}{c}{Extraction / pooling region} \\
\cmidrule(lr){2-4}
Head representation & Terminal & Pooled response & Pooled prompt + response \\
\midrule
Complete head output & 0.8910 / 0.8986 & 0.8790 / 0.8909 & 0.8430 / 0.8640 \\
Current-value contribution & 0.8658 / 0.8604 & \textbf{0.9061} / \textbf{0.9071} & 0.8586 / 0.8777 \\
\bottomrule
\end{tabular}
\caption{\textbf{Representation and pooling ablation on RAGTruth/Mistral.} Each cell reports AUROC / AUPRC on the same test responses, using the same probing and sparse supervision setup as \method. Complete outputs are the full pre-$W_O$ attention-head outputs; current contributions are $\alpha_{t,h,t}v_{t,h}$. Pooled representations are computed as representation means.}
\label{tab:response-representation}
\end{table}

Table~\ref{tab:response-representation} shows that current-value contributions are weaker than complete head outputs at the terminal position, but perform best when pooled across the response. Consistent with the analysis in Section~\ref{sec:hallucination-axis}, pooling does not improve complete head outputs. Including prompt positions lowers AUROC for both pooled representations. These results support combining current-value contributions with response pooling rather than treating either choice as independently superior. 

Appendix~\ref{app:matched-reader} extends this matched comparison to all twelve settings. With the fitting procedure held fixed, the response-pooled representation achieves higher AUPRC in all twelve settings and higher AUROC in eleven, with the remaining AUROC tied. The differences are largest on RAGTruth and RAGognize, while the two representations are closer on RAGBench and HDM-Overall. For this control, RAGBench uses the full available training set and HDM uses the overall hallucination label, so these rows are not directly comparable to the corresponding main-table results. Additional ablations examine temporal attention weighting, normalization, and prompt-value inclusion (Appendix~\ref{app:response-representation}), and context interventions with a fixed answer (Appendix~\ref{app:frozen-context-interventions}).
    
Our controls do not establish that the hallucination signal is specific to only the value space. Matched comparisons across query, key, and value projections perform similarly (Appendix \ref{app:representation-controls}), and a fitted low-dimensional projection of the hidden state performs comparably to native values, while the full hidden state performs worse. This suggests that the majority of the benefit comes from probing a low-dimensional representation of the hidden state rather than from value space in particular. We choose the value space because the current-position value sum is a natural summary of the pooled decomposed attention outputs; furthermore, the learned value-space reduction is available directly from the trained model, with no additional fitting required. 

\subsection{Attribution Within a Response}
\label{app:response-attribution}

\begin{figure}[h]
\centering
\includegraphics[width=.95\linewidth]{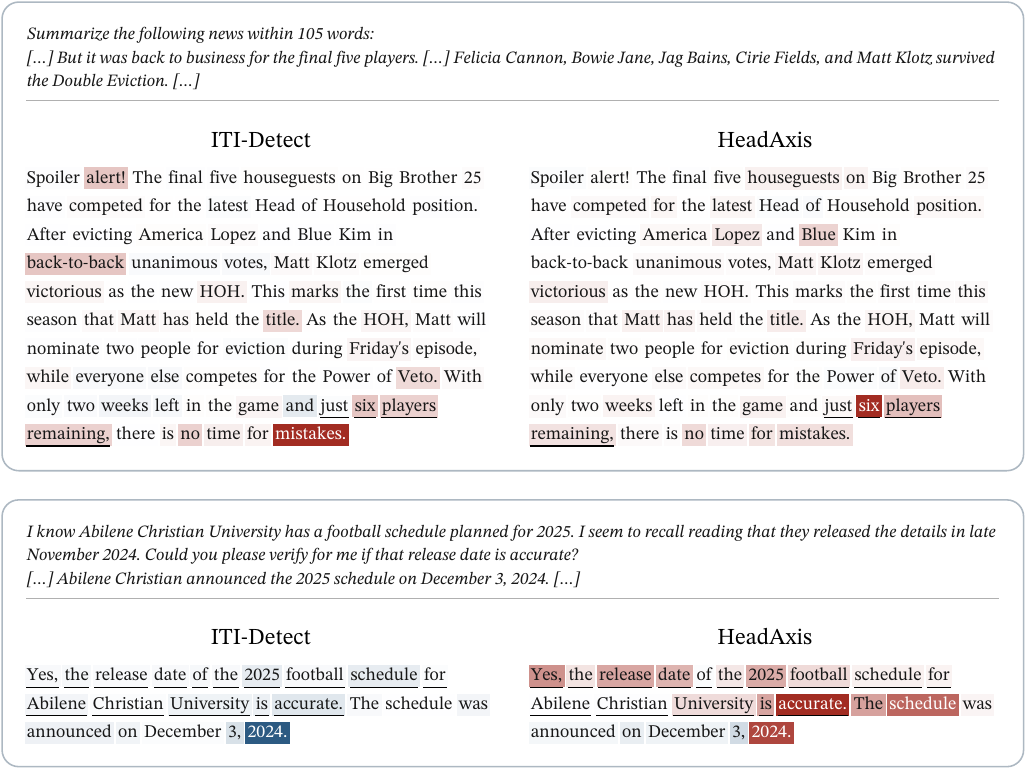}
\caption{\textbf{Position-level contributions to the hallucination score.} Red marks positions that push the detector toward hallucination, while blue marks positions that push it toward a faithful prediction. \method decomposes its score across generated positions, while ITI-Detect decomposes its terminal head output across the positions attended to by the final query. The displayed source excerpts are shortened; both methods use the full input.}
\label{fig:rag-attribution}
\end{figure}

Because both \method and ITI-Detect use linear scores, their response-level predictions can be decomposed into contributions from individual positions. Appendix~\ref{app:localization} gives the full decomposition. Figure~\ref{fig:rag-attribution} shows these contributions for one RAGTruth response and one RAGognize response.

In the RAGTruth example, the unsupported claim is that six players remain. \method assigns its largest increase in hallucination score to ``six,'' while ITI-Detect's score is raised by several positions near the end of the response. In the RAGognize example, the response first incorrectly confirms a November release date and later gives the correct December 3, 2024 date. The incorrect confirmation raises the \method hallucination score, while it contributes little to ITI-Detect. Instead, the correct ending lowers ITI-Detect's hallucination score.

These examples show how the two representations distribute evidence differently within a response. The terminal state-based discriminator used by ITI is influenced more strongly by positions near the end of the response and by earlier positions relevant to the terminal output. \method assigns contributions directly across generated positions, allowing an earlier unsupported claim to raise the hallucination score even when it is less relevant to the final token.

\subsection{Truthfulness Detection on TruthfulQA}

We also evaluate whether the \method representation is useful for truthfulness detection beyond contextual hallucination. On TruthfulQA, we classify candidate answers using LLaMA-2-7B-Chat with five question-disjoint folds. Both representations use the same headwise $\ell_2$ logistic probes and sparse outer readout used for contextual hallucination detection.

\begin{table}[h]
\centering
\begin{tabular}{lcc}
\toprule
Representation & AUROC & AUPRC \\
\midrule
ITI terminal complete-head output & .9140 & .9024 \\
\method response representation & \textbf{.9339} & \textbf{.9206} \\
\bottomrule
\end{tabular}
\caption{\textbf{Truthfulness detection on TruthfulQA.} Metrics are averaged over five question-disjoint test folds. The ITI row uses its terminal attention-head representation in the same response-level detection pipeline as \method.}
\label{tab:truthfulqa-detection}
\end{table}

\method improves both AUROC and AUPRC in all five folds (Table~\ref{tab:truthfulqa-detection}), with paired confidence intervals for both improvements excluding zero. This indicates that the response representation captures information relevant to truthfulness as well as contextual faithfulness, despite the two tasks having different objectives.

We also explore whether the \method representation can be used for steering, with mixed results. The experiments and results are reported in Appendix~\ref{app:steering}.
\section{Conclusion}

We introduced \methodsc, a response-level contextual hallucination detector built from linear probes over attention-head value representations. \methodsc aggregates current-position value contributions across the generated response, allowing each head to capture information distributed across multiple response positions. Across four RAG hallucination benchmarks and three model families, \methodsc performs strongly against existing white-box detectors, including both headwise probing and response-pooling baselines.

Our analyses show that the learned signal extends beyond the setting in which it is fitted. %Frozen detectors 
Detectors retain predictive performance when transferred to unseen datasets, and position-level score decompositions show how unsupported %regions 
spans within a response can contribute to the final hallucination score. The same response representation also improves truthfulness detection on TruthfulQA.

Ablations further show that the benefit comes from the response-level representation rather than value space alone: current-position contributions work best when pooled across the response, while other low-dimensional projections contain similar hallucination-related information. Value space provides a natural representation for decomposing attention-head outputs without requiring an additional learned projection. Together, these results show that contextual hallucination is reflected in linearly accessible internal representations that can support accurate and interpretable response-level detection.

\section*{AI Use Statement}

We used generative AI tools to assist with research execution, including data processing, code generation, and experiment execution. We also used generative AI tools for literature discovery and reference checking. During manuscript preparation, generative AI was used to draft and revise text at the sentence and paragraph level. AI-generated text was reviewed and edited by the authors before inclusion in the paper.

All methodological and mathematical suggestions were checked against the implemented method, and all reported numerical results were produced by our experimental pipeline. Suggested literature and bibliographic information were verified against the original sources. 

We did not use generative AI tools for ideation, generating synthetic datasets or proving mathematical claims. We take responsibility for the final content of this work, including text, claims, analyses, and artifacts produced with the aid of generative AI.

\section*{Reproducibility Statement}

We provide detailed data and evaluation protocols in the appendix, including dataset construction, evaluation populations, label definitions, and cross-validation procedures. The appendix also specifies the \method extraction and fitting procedure, classifier settings, and representation ablations. We release source code for feature extraction, model fitting, and reproduction of the \method results at \url{https://github.com/DFKI-NLP/headaxis}. The paper identifies the models and public datasets used in our experiments.

\subsubsection*{Acknowledgments}
This work was funded by the German Federal Ministry of Research, Technology and Space (BMFTR) under the GenKI4Media project (grant 01MK25004E).

\bibliography{iclr2027_conference}
\bibliographystyle{iclr2027_conference}

\appendix
\section{Data and Evaluation Protocol}
\label{app:protocol}

\paragraph{Dataset statistics.}
Table~\ref{tab:populations} gives the statistics of the datasets used for response-level detection and cross-dataset transfer. The RAGognize evaluation uses the official training and test splits, including both answerable and unanswerable contexts. Qwen uses the LLaMA-generated responses on RAGTruth and RAGognize. We include RAGBench responses with a valid adherence label and nonempty response from the official splits. To limit the influence of large configurations during fitting, we retain up to 250 training responses from each of the 12 configurations; the test set is not capped. HDM uses the synthetic subset with contextual hallucination labels. We use the larger \code{synthetic} split of HDM-Bench rather than the smaller \code{mr} split, which contains 199 examples randomly assigned for human annotation.

\begin{table}[!htbp]
\centering\small
\begin{tabular}{llrrrr}
\toprule
Dataset & Model & Train $N$ & Train H & Test $N$ & Test H \\
\midrule
RAGTruth & LLaMA-2-7B & 2515 & 1606 & 450 & 226 \\
RAGTruth & Mistral & 2515 & 1702 & 450 & 251 \\
RAGognize & LLaMA-2-7B & 1842 & 1007 & 2781 & 1522 \\
RAGognize & Mistral & 1842 & 624 & 2781 & 891 \\
\midrule
RAGBench & All models & 2999 & 547 & 11802 & 1677 \\
HDM-Context & All models & \multicolumn{2}{c}{5-fold evaluation} & 1118 & 835 \\
\bottomrule
\end{tabular}
\caption{Dataset statistics. H is the number of hallucinated responses.}
\label{tab:populations}
\end{table}

\paragraph{Label and metric conventions.}
For RAGBench, we use the response-level \code{adherence\_score} label and treat responses that are not fully supported by the supplied context as hallucinated. For HDM-Bench, we use \code{is\_ctx\_hallucination}, which captures contextual unsupportedness rather than overall factual error; we refer to this evaluation as HDM-Context. We report AUROC and AUPRC, with AUPRC computed as average precision. Significance tests for the main results are reported in Appendix~\ref{app:significance}.

\section{\method Implementation}
\label{app:valueaxis}

\paragraph{Extraction.}
\method pools the states at positions $s$ through $T$, as defined in Section~\ref{sec:hallucination-axis}. The first included state is at the position of the first generated token, and the last is the state used to predict the final answer token.

For models with grouped-query attention, $h$ indexes query heads rather than distinct value projections. Query heads that share a value projection can still produce different response representations because their diagonal attention weights differ across heads and positions.

\paragraph{Normalization and standardization.}
For numerical stability, the denominator of the $\ell_2$ normalization is lower-bounded at $10^{-6}$. Each normalized head representation is then standardized using means and scales estimated from the training data. If $m_h$ and $d_h$ denote these statistics, the representation supplied to the probe is
\begin{equation}
\tilde q_h=(q_h-m_h)\oslash d_h,
\end{equation}
where $\oslash$ denotes element-wise division.

Probe scores are standardized again before they are combined:
\begin{equation}
\tilde s_h=\frac{s_h-\mu_h}{\tau_h},
\end{equation}
where $\mu_h$ and $\tau_h$ are estimated from training scores. 

\paragraph{Fitting.}
Each head probe is an unweighted $\ell_2$-regularized logistic regression with $C=1$, fitted with \texttt{lbfgs} for at most 1,000 iterations. To fit the final classifier, we generate three-fold grouped out-of-fold head scores, using source or question groups as appropriate. Within each fold, the representation standardizers and head probes are fitted on the remaining folds and applied to the held-out examples.

The resulting out-of-fold scores are used to estimate $\mu_h$ and $\tau_h$ and to fit the final classifier. This classifier is class-balanced logistic regression with an $\ell_1$ penalty, $C=9/N_{\mathrm{train}}$, fitted with \texttt{liblinear} for at most 5,000 iterations. The penalty was selected once on the RAGTruth/LLaMA-2-7B training set and held fixed across all datasets and models.

For evaluation, the representation standardizers and head probes are refitted on the full training set. The score standardizer and final classifier remain those fitted from the out-of-fold training scores. No evaluation examples are used for fitting or standardization.

For HDM-Context, this procedure is repeated within each of five stratified evaluation folds with shuffle seed 0. TruthfulQA uses the separate question-disjoint fitting procedure described in Appendix~\ref{app:tqa-detection}.

\section{Baseline Implementation and Evaluation}
\label{app:baselines}

We use released implementations when available and otherwise reproduce the published method. Dataset-specific fitting and model selection use only training data; for HDM-Context, these steps are repeated within each evaluation fold.

\subsection{ITI-Detect}

ITI-Detect adapts the terminal complete pre-$W_O$ attention-head representations of \citet{li2023iti} to response classification. We fit an $\ell_2$-regularized logistic probe to each head with $C=1$ and at most 1,000 iterations. Probe fitting and head selection use a group-disjoint training/validation split with seed 0. Heads are ranked by validation accuracy, and the top 48 are retained. Their scores are standardized using training-set mean and standard deviation and averaged with equal weights. Because the probes predict non-hallucination, we negate the average to obtain a hallucination score.

\subsection{ReDeEP}

ReDeEP~\citep{sun2025redeep} combines external-context similarity (ECS) with a parametric-knowledge score (PKS). We use the released chunk-level functions, a BGE-base encoder, and 256-character chunks with 20-character overlap. We use the JSD divergence as defined by the paper rather than the released divergence implementation. The LLaMA copying-head candidates come from the released list; for Mistral and Qwen, we reproduce the Appendix-B full-vocabulary trace and Gershgorin-bound selection procedure. 

Using a fixed group-disjoint training/validation split with seed 0, we rank candidate head and layer features, fit min--max scales, and select the number of heads, number of layers, and $\beta\in\{0.1,0.2,\ldots,1.9\}$ by validation AUROC. The response score is obtained by averaging $\mathrm{PKS}-\beta\,\mathrm{ECS}$ across response chunks. 

\subsection{NoVo: Response-Level Adaptation}

NoVo~\citep{ho2025novo} uses attention-head output norms. For response-level detection, we extract the Euclidean norm of every terminal complete pre-$W_O$ head output. These features are standardized using training-set statistics and passed to a class-balanced $\ell_1$-regularized logistic classifier with $C=0.1$, fitted using \texttt{liblinear} with seed 0 and at most 4,000 iterations. The predicted hallucination probability is used as the response score.

\subsection{TPA}

TPA~\citep{lu-etal-2026-tpa} uses the released next-token probability attribution code together with the authors' part-of-speech aggregation, producing 126 response features. We use the released classifier training procedure with a 50-trial Optuna search and five-fold cross-validation on the training data. For each of five seeds, five XGBoost models are fitted and their predicted probabilities are averaged. Reported metrics are averaged over the five resulting ensembles.

\subsection{Lookback Lens}

Lookback Lens~\citep{chuang-etal-2024-lookback} represents each head by the ratio between its mean attention to the supplied context and its mean attention to the generated prefix. We use the released ratio computation and temporal aggregation over the full response, followed by the released logistic-regression classifier. The classifier predicts non-hallucination, so the response hallucination score is one minus its predicted probability. We retain the prompt formatting and prediction-position convention used by the released implementation.

\subsection{SAPLMA: Response-Level Adaptation}

Following \citet{azaria-mitchell-2023-internal}, SAPLMA uses terminal residual hidden states for classification. For a model with $L$ layers, we evaluate candidate states at
\[
\{\lfloor L/2\rfloor,L-12,L-8,L-4,L\},
\]
removing duplicates. Each candidate layer is evaluated with three MLP fits on a group-disjoint training/validation split with seed 0. The MLP has hidden widths 256, 128, and 64 with ReLU activations and is trained for five epochs with Adam, a learning rate of $10^{-3}$, and batch size 64.

We select the layer with the highest mean validation AUROC and then fit three classifiers on the complete training partition. The reported score is the mean of their test metrics.

\subsection{RAGLens}

RAGLens~\citep{xiong2026toward} uses sparse-autoencoder features together with the released feature encoding, mutual-information feature selection, and Explainable Boosting Machine classifier. We use the released LLaMA SAE at layer 15 and model-specific SAEs at layer 16 for Mistral and layer 22 for Qwen. The SAE parameters remain fixed during detector fitting. Feature selection and classifier training use only the training partition, and response probabilities are obtained from the released prediction procedure.

\subsection{PoolingE}

We reconstruct PoolingE from \citet{ch-wang-etal-2024-androids}, as an official implementation was not available. We extract post-attention and post-MLP residual states at each response-token position, excluding prompt positions. For each sublayer, a learned-query softmax pooling operation produces a response representation that is classified by a bias-free linear probe.

Training examples are divided into group-disjoint fitting and validation sets in a 7:1 ratio with seed 42. Probes are trained with Adam, no weight decay, batch sizes in $\{20,50,100\}$, learning rates in $\{10^{-3},10^{-2},10^{-1}\}$, and validation-loss early stopping with patience 10. A shared hyperparameter setting is selected by mean validation F1 across sublayers, with mean validation loss used to break ties.

PoolingE combines the frozen probe probabilities using a bias-free logistic classifier trained with the same optimization settings. 

\subsection{Truthfulness Separator Vector}

Truthfulness Separator Vector (TSV)~\citep{park2025steer} learns an additive residual direction while keeping the model parameters fixed. We use decoder layer 9, intervention strength 5, and seed 42. From the training split, 32 labeled examples are reserved as exemplars and 128 as validation examples; the remaining examples are used by the pseudo-labeling procedure.

Both training stages run for 20 epochs with AdamW at a learning rate of 0.005, using optimal-transport pseudo-labeling and moving-average class centroids. The epoch is selected by validation AUROC. We reverse the resulting truthfulness score so that larger values indicate hallucination.

\subsection{RAGognizer}
\label{app:ragognizer}

RAGognizer~\citep{ridder2026ragognizerhallucinationawarefinetuningdetection} jointly trains LoRA adapters and a token-level hallucination classifier. Because the LoRA adapters modify the model representations used for detection, we report it separately from the frozen-model baselines.

We use the released {\small\texttt{F4biian/RAGognizer-Qwen3-4B-Instruct-2507}} checkpoint without target-dataset refitting. The response score is the maximum hallucination probability across assistant tokens. For RAGTruth and RAGognize, we retain the released chat formatting; RAGBench and HDM-Context use the detector's document/user formatting. RAGognizer uses its released Qwen model, LoRA adapters, and detection classifier for all four datasets.

Table~\ref{tab:ragognizer} compares RAGognizer with \method using Qwen3-4B on the same response populations. For RAGTruth and RAGognize, both methods are evaluated on the LLaMA-generated responses used for the Qwen3-4B results in Table~\ref{tab:main}. RAGBench and HDM-Context use the shared external response sets.

\begin{table}[!htbp]
\centering
\small
\begin{tabular}{lcccc}
\toprule
& \multicolumn{2}{c}{RAGognizer} &
  \multicolumn{2}{c}{\method (Qwen3-4B)} \\
\cmidrule(lr){2-3}\cmidrule(l){4-5}
Dataset & AUROC & AUPRC & AUROC & AUPRC \\
\midrule
RAGTruth
& .763 & .734
& \textbf{.856} & \textbf{.873} \\

RAGognize
& .931 & .945
& \textbf{.946} & \textbf{.959} \\

RAGBench
& .801 & .374
& \textbf{.868} & \textbf{.551} \\

HDM-Context
& .904 & .960
& \textbf{.906} & \textbf{.963} \\
\bottomrule
\end{tabular}
\caption{\textbf{Comparison with RAGognizer.}
\method uses Qwen3-4B for scoring. For RAGTruth and RAGognize, both methods are evaluated on the LLaMA-generated response populations used for the Qwen3-4B results in Table~\ref{tab:main}. RAGBench and HDM-Context use the same external response sets. Bold indicates the higher score within each comparison.}
\label{tab:ragognizer}
\end{table}

\section{Black-box comparison}
\label{app:minicheck}

MiniCheck \citep{tang-etal-2024-minicheck} is a fixed external verifier and requires no training on the evaluated datasets. We use {\small\texttt{lytang/MiniCheck-Flan-T5-Large}}. Each response is split into sentences, and MiniCheck estimates the support of each sentence from the supplied context. When the context is divided into multiple document chunks, we retain the highest support probability for each sentence. The response-level hallucination score is
\begin{equation}
s_{\mathrm{MiniCheck}}
=
1-\min_t p_{\mathrm{support},t},
\end{equation}
so a response receives a high hallucination score when at least one sentence has low support from the context.

\begin{table}[!htbp]
\centering
\small
\begin{tabular}{llrrrr}
\toprule
Dataset & Response population & $N$ & H & AUROC & AUPRC \\
\midrule
RAGTruth & LLaMA-2 & 450 & 226 & .7675 & .7408 \\
RAGTruth & Mistral & 450 & 251 & .8223 & .8502 \\
RAGognize & LLaMA-2 & 2,781 & 1,522 & .6594 & .6844 \\
RAGognize & Mistral & 2,781 & 891 & .6351 & .4521 \\
RAGBench & Shared responses & 11,802 & 1,677 & .6411 & .2316 \\
HDM-Context & Shared responses & 1,118 & 835 & .8573 & .9389 \\
\bottomrule
\end{tabular}
\caption{\textbf{MiniCheck response-level hallucination detection.} $H$ denotes responses labeled as hallucinated. Scores are lower than \method.}
\label{tab:minicheck}
\end{table}

\section{Statistical Significance}
\label{app:significance}

We compare \method{} with the numerical second-best method for each metric in Table~\ref{tab:main}. We test each difference with a paired bootstrap. In each of 9,999 resamples, we redraw the test set with replacement and recompute the difference between \method{} and the other method on the same responses. Responses that come from the same source document or question are kept together when resampling, since they are not independent. The two-sided $p$-value for each difference is computed from the standard error of the resampled differences, and Holm correction is applied across all 24 dataset--model--metric comparisons.

\begin{table*}[!htbp]
\centering
\setlength{\tabcolsep}{4.5pt}
\resizebox{\textwidth}{!}{%
\begin{tabular}{lllrrlrr}
\toprule
& & \multicolumn{3}{c}{AUROC} & \multicolumn{3}{c}{AUPRC} \\
\cmidrule(lr){3-5}\cmidrule(l){6-8}
Dataset & Model & Second-best & $\Delta$ & Holm $p$
& Second-best & $\Delta$ & Holm $p$ \\
\midrule

RAGTruth & LLaMA-2
& RAGLens & +.0129 & 1.0000
& RAGLens & +.0042 & 1.0000 \\

RAGTruth & Mistral
& PoolingE & +.0187 & 1.0000
& Lookback Lens & +.0129 & 1.0000 \\

RAGTruth & Qwen3
& PoolingE & +.0059 & 1.0000
& RAGLens & +.0127 & 1.0000 \\

\addlinespace
RAGognize & LLaMA-2
& RAGLens & \textbf{+.0170} & $\mathbf{.0053^{**}}$
& RAGLens & \textbf{+.0215} & $\mathbf{.0004^{***}}$ \\

RAGognize & Mistral
& SAPLMA & +.0097 & .8630
& SAPLMA & +.0253 & .0532 \\

RAGognize & Qwen3
& RAGLens & \textbf{+.0146} & $\mathbf{<.0001^{***}}$
& RAGLens & \textbf{+.0109} & $\mathbf{<.0001^{***}}$ \\

\addlinespace
RAGBench & LLaMA-2
& ITI-Detect & \textbf{+.0144} & $\mathbf{.0009^{***}}$
& Lookback Lens & \textbf{+.0435} & $\mathbf{<.0001^{***}}$ \\

RAGBench & Mistral
& ITI-Detect & \textbf{+.0112} & $\mathbf{.0142^{*}}$
& ITI-Detect & \textbf{+.0379} & $\mathbf{<.0001^{***}}$ \\

RAGBench & Qwen3
& ITI-Detect & \textbf{+.0143} & $\mathbf{.0004^{***}}$
& ITI-Detect & \textbf{+.0375} & $\mathbf{.0002^{***}}$ \\

\addlinespace
HDM-Context & LLaMA-2
& RAGLens & +.0009 & 1.0000
& RAGLens & -.0005 & 1.0000 \\

HDM-Context & Mistral
& ITI-Detect & +.0055 & 1.0000
& ITI-Detect & +.0013 & 1.0000 \\

HDM-Context & Qwen3
& ITI-Detect & +.0016 & 1.0000
& ITI-Detect & +.0005 & 1.0000 \\

\bottomrule
\end{tabular}
}
\caption{\textbf{Paired tests against the numerical second-best method in each main-table metric column.}
$\Delta$ is \method{} minus the named method. Significance is assessed with a paired bootstrap (9,999 resamples), in which responses that share a source document or question are resampled together; $p$-values are two-sided. Holm correction is applied across all 24 dataset--model--metric comparisons. Bold indicates comparisons that remain significant after correction; $^*$, $^{**}$, and $^{***}$ denote adjusted $p<.05$, $p<.01$, and $p<.001$.}
\label{tab:response-pvalues}
\end{table*}

Results are shown in Table \ref{tab:response-pvalues}. The largest and most consistent differences occur on RAGBench, where \method{} improves over the second-best method for both metrics with all three models. On RAGognize, the differences are statistically resolved for LLaMA-2 and Qwen3, while the Mistral comparison is smaller. The differences on RAGTruth and HDM-Context are not statistically resolved after correction.

\paragraph{Pooled comparison against each baseline.}
The tests above compare \method{} with the best baseline in each setting, which changes from setting to setting. As an additional analysis, we compare \method{} with each individual baseline pooled over all 12 model--dataset settings. For each baseline, we average the difference in AUROC and in AUPRC over the 12 settings and test this mean difference with 9,999 paired bootstrap resamples. Table~\ref{tab:pooled-tests} shows that \method{} improves on every baseline in both metrics, with all comparisons significant after Holm correction. 

% Pooled paired tests: HeadAxis vs. each baseline over all 12 model--dataset settings.
\begin{table}[!htbp]
\centering\small
\setlength{\tabcolsep}{5pt}
\begin{tabular}{lccrr}
\toprule
& \multicolumn{2}{c}{Baseline mean} & \multicolumn{2}{c}{\method{} minus baseline [95\% CI]} \\
\cmidrule(lr){2-3}\cmidrule(l){4-5}
Baseline & AUROC & AUPRC & $\Delta$ AUROC & $\Delta$ AUPRC \\
\midrule
ITI-Detect & .8524 & .7795 & $+2.04$ [1.54, 2.54] & $+2.83$ [2.25, 3.41] \\
RAGLens & .8522 & .7837 & $+2.06$ [1.54, 2.56] & $+2.41$ [1.83, 3.00] \\
Lookback Lens & .8460 & .7790 & $+2.67$ [2.21, 3.15] & $+2.88$ [2.34, 3.42] \\
SAPLMA & .8323 & .7571 & $+4.04$ [3.41, 4.67] & $+5.07$ [4.30, 5.84] \\
NoVo & .8070 & .7221 & $+6.57$ [5.85, 7.29] & $+8.57$ [7.66, 9.43] \\
TPA & .7939 & .7166 & $+7.88$ [7.18, 8.61] & $+9.12$ [8.30, 9.95] \\
PoolingE & .7855 & .7184 & $+8.73$ [7.89, 9.58] & $+8.94$ [7.89, 9.99] \\
TSV & .6989 & .6135 & $+17.38$ [16.36, 18.39] & $+19.43$ [18.21, 20.51] \\
ReDeEP & .6686 & .5968 & $+20.41$ [19.27, 21.56] & $+21.10$ [19.79, 22.26] \\
\bottomrule
\end{tabular}
\caption{\textbf{Pooled comparison of \method{} with each baseline over all 12 settings.} Means are taken over the 12 model--dataset settings; \method{}'s own mean is .8727 AUROC and .8078 AUPRC. Differences are in percentage points, with 95\% bootstrap intervals. Every comparison is strongly significant after Holm correction ($p<.001$).}
\label{tab:pooled-tests}
\end{table}

\section{Computational Analysis}
\label{app:compute}

Wall-clock runtime is difficult to compare directly across methods because implementations differ in hardware use, batching, caching, and preprocessing. We therefore summarize the main computation required to score a response and to fit each detector. A model pass denotes one teacher-forced pass over the context and response. Table~\ref{tab:compute} gives this summary, and Table~\ref{tab:measured-cost} reports measured latency and memory for \method{}.

\begin{table*}[!htbp]
\centering
\small
\begin{tabularx}{\textwidth}{lXX}
\toprule
Method & Response scoring & Fitting and preparation \\
\midrule

\method
& One model pass; current-position values and attention weights
& One $\ell_2$ probe per head and a sparse $\ell_1$ classifier \\

ITI-Detect
& One model pass; terminal attention-head outputs
& One probe per head; validation selects 48 heads \\

NoVo
& One model pass; terminal head-output norms
& One $\ell_1$ logistic classifier \\

SAPLMA
& One model pass; terminal residual states
& Layer selection and three MLP classifiers \\

Lookback Lens
& One model pass; attention maps across the response
& One logistic classifier \\

ReDeEP
& One model pass plus BGE encoding of response chunks
& Head/layer selection, $\beta$ tuning, and copying-head identification \\

RAGLens
& One model pass followed by SAE encoding
& Feature selection and EBM classifier; model-specific SAE required \\

PoolingE
& One model pass; post-attention and post-MLP states
& Pooling probes across sublayers and a final logistic classifier \\

TPA
& Tokenwise next-token probability attribution
& POS aggregation, hyperparameter search, and XGBoost ensembles \\

TSV
& Model inference with the learned residual intervention
& Two 20-epoch training stages with pseudo-labeling \\

\bottomrule
\end{tabularx}
\caption{\textbf{Computational requirements of the evaluated white-box detectors.}
The table summarizes the main computation required to score a response and the dataset-specific fitting or preparation required by each method.}
\label{tab:compute}
\end{table*}

\method, ITI-Detect, NoVo, SAPLMA, and Lookback Lens obtain the required model quantities from a single pass over the context and response. \method additionally fits one linear probe per head and a sparse final classifier, but does not require an auxiliary neural model or separately trained representation. ReDeEP, RAGLens, PoolingE, TPA, and TSV require additional preprocessing, model-specific preparation, or more extensive fitting.

\paragraph{Measured latency and memory.}
Table~\ref{tab:measured-cost} reports measured cost on 12 RAGTruth/Mistral-7B examples on one L40S GPU. Total input length for these examples is 344 / 789 / 1,990 tokens (minimum / median / maximum): 322 / 615 / 1,532 for the prompt including the retrieved context and 6 / 159 / 458 for the response. All five rows come from a single job. Times cover prompt formatting, tokenization, transfer of the input to the GPU, the forward pass, and, for the three probing rows, feature extraction; the two inference rows are the forward pass alone with the same formatting and tokenization. Detector scoring is excluded and was timed separately, at 0.79 ms per response for \method{} and 0.57 ms for matched terminal probing on average.

\begin{table}[!htbp]
\centering\small
\begin{tabular}{lrr}
\toprule
Method & Time per response (ms) & Peak GPU memory (GiB) \\
\midrule
Inference, SDPA attention & 83.2 & 13.72 \\
Inference, eager attention & 112.9 & 14.55 \\
Matched terminal probing & 115.1 & 14.55 \\
\method{}, implementation used for all reported results & 172.5 & 15.03 \\
\method{}, diagonal-only extraction & 86.6 & 13.72 \\
\bottomrule
\end{tabular}
\caption{\textbf{Measured latency and peak GPU memory} on 12 RAGTruth/Mistral-7B examples on one L40S GPU.}
\label{tab:measured-cost}
\end{table}

The implementation behind all results reported in this paper materializes full attention matrices. It takes 2.1 times as long as plain SDPA inference and 1.5 times as long as matched terminal probing, with 1.3 GiB higher peak memory than plain inference. Much of this overhead comes from leaving the fused attention kernel: eager-attention inference alone takes 112.9 ms.

\method{} needs only the diagonal attention weights. We therefore also implemented a diagonal-only extractor that runs one forward pass with the fused attention kernel and computes each diagonal weight as $\exp(q_t^{\top}k_t\cdot\mathrm{scale}-\mathrm{LSE}_t)$, where $\mathrm{LSE}_t$ is the log-sum-exp normalizer of row $t$ and $q_t$, $k_t$ are taken after the rotary position embedding. No full attention matrix is built. This version adds about 4\% to plain SDPA inference and no measurable peak memory. On the 12 examples, its features differ from those of the original extractor by at most 0.18\% in relative terms, and the resulting detector scores differ by at most 0.001.

Detector fitting is a separate one-time cost. Fitting the \method{} detector on RAGognize/Mistral (1,842 training responses) took 696 seconds on four CPUs.

\section{Representation Ablations}
\label{app:response-representation}

We study several choices in the \method representation on RAGTruth/Mistral. Unless stated otherwise, the comparisons use the same response labels, normalization, headwise logistic probes, grouped out-of-fold fitting, and final sparse classifier as the main detector. The \method configuration was fixed before these ablations were run. They were conducted after the main experiments, are reported on the RAGTruth/Mistral test set for illustration, and were not used for any design or hyperparameter decisions.

\subsection{Temporal Weighting}
\label{app:weight}

\method weights each current value by its diagonal attention coefficient before pooling. In Table~\ref{tab:temporal-weights}, we compare this with uniform pooling and apply the same weighting choices to complete head outputs. Because the pooled vector is subsequently normalized, mean and sum pooling differ only by a positive scalar and are equivalent here.

\begin{table}[!htbp]
\centering\small
\begin{tabular}{lllrr}
\toprule
Representation & Temporal weight & Final penalty & AUROC & AUPRC \\
\midrule
Current value & Uniform & $\ell_1$ & .8826 & .8879 \\
Current value & Diagonal attention & $\ell_1$ & \textbf{.9061} & \textbf{.9071} \\
Current value & Uniform & $\ell_2$ & .8755 & .8785 \\
Current value & Diagonal attention & $\ell_2$ & .8986 & .8960 \\
\addlinespace
Complete output & Uniform & $\ell_1$ & .8792 & .8908 \\
Complete output & Diagonal attention & $\ell_1$ & .8864 & .8960 \\
Complete output & Uniform & $\ell_2$ & .8706 & .8848 \\
Complete output & Diagonal attention & $\ell_2$ & .8838 & .8892 \\
\bottomrule
\end{tabular}
\caption{\textbf{Temporal-weighting comparison on RAGTruth/Mistral.}
Diagonal attention weighting is applied before pooling.}
\label{tab:temporal-weights}
\end{table}

Diagonal attention weighting improves both representations, with a larger improvement for current values. The response-pooled current-value representation with diagonal weighting and an $\ell_1$ final classifier gives the strongest result in this comparison.

\paragraph{Normalization order.}
We additionally compare normalizing the pooled representation
(Eq.~\ref{eq:va_norm}) with normalizing each
current-position contribution before pooling. As shown in
Table~\ref{tab:norm-order}, normalization after pooling
performs better on both metrics, and the difference remains significant after Holm correction
(paired bootstrap, $p=.007$ for AUROC and $p=.023$ for AUPRC). Normalizing individual
contributions removes their positive diagonal attention
coefficients (Eq.~\ref{eq:va_cancel}), while normalization after pooling
preserves their relative influence on the response representation.

\begin{table}[!htbp]
\centering\small
\begin{tabular}{lrr}
\toprule
Normalization & AUROC & AUPRC \\
\midrule
Per token, before pooling & .8840 & .8872 \\
After pooling (HeadAxis) & \textbf{.9061} & \textbf{.9071} \\
\bottomrule
\end{tabular}
\caption{\textbf{Normalization-order ablation on RAGTruth/Mistral.}
Both variants use the same probing and aggregation pipeline.}
\label{tab:norm-order}
\end{table}

\subsection{Role of Diagonal Attention Weights}
\label{app:alpha-controls}

We examine whether the diagonal attention weights alone account for the performance of the \method representation. We evaluate on the same RAGTruth/Mistral split used for the main experiments.

We first compare the full $\alpha$-weighted value representation with two $\alpha$-only representations and with value vectors pooled uniformly by replacing $\alpha_{t,t}$ with 1. We then test whether the information in the attention weights can be recovered by combining $\alpha$-only scores with scores from the uniformly pooled value representation in a single sparse classifier.

\begin{table}[!htbp]
\centering
\small
\begin{tabular}{lrr}
\toprule
Representation & AUROC & AUPRC \\
\midrule
$\alpha$ only: mean per head & .8493 & .8441 \\
$\alpha$ only: mean, spread, and maximum & .8582 & .8566 \\
Uniform value vectors & .8826 & .8879 \\
Uniform values + $\alpha$-only scores & .8827 & .8881 \\
Uniform values + $\alpha$-only scores, tuned & .8846 & .8899 \\
$\alpha$-weighted value vectors & \textbf{.9061} & \textbf{.9071} \\
\bottomrule
\end{tabular}
\caption{\textbf{Controls for diagonal attention weighting on RAGTruth/Mistral.}
Uniform values replace each diagonal attention coefficient with 1 before pooling. The additive controls combine scores from the uniform-value and $\alpha$-only representations in a single sparse classifier; the tuned variant selects its regularization strength using training-only validation data.}
\label{tab:alpha-controls}
\end{table}

Attention weights alone are predictive, but they do not account for the full result. The stronger $\alpha$-only representation reaches .8582 AUROC and .8566 AUPRC, while uniformly pooled value vectors reach .8826 and .8879. Applying the diagonal weights before pooling increases performance further to .9061 AUROC and .9071 AUPRC.

Combining $\alpha$-only scores with uniformly pooled value scores does not recover this improvement: the additive classifier reaches .8827/.8881, or .8846/.8899 after selecting its regularization strength on training-only validation data. In the fixed-penalty fit, the sparse classifier assigns zero coefficients to the $\alpha$-only features. These results suggest that weighting the value vectors before pooling captures information that is not reproduced by adding separate attention-weight and value-based scores. 

\subsection{Normalization and Prompt Inclusion}
\label{app:normalization}

\begin{table}[!htbp]
\centering\small
\begin{tabular}{lrr}
\toprule
Representation & AUROC & AUPRC \\
\midrule
Response current values, raw & .8084 & .8844 \\
Response current values, normalized & \textbf{.8150} & \textbf{.8905} \\
Question plus response, normalized & .8063 & .8856 \\
Question, context and response, normalized & .7425 & .8439 \\
\bottomrule
\end{tabular}
\caption{\textbf{Normalization and prompt-inclusion controls.}
Results are reported on a held-out portion of the RAGTruth/LLaMA-2 training set rather than the official test set.}
\label{tab:norm-prompt}
\end{table}

We next examine vector normalization and the inclusion of prompt information in Table~\ref{tab:norm-prompt}. Normalization gives a modest improvement on this development split. Adding the question does not improve over the response-only representation, while including the full prompt substantially reduces performance. Normalization removes the overall magnitude of the pooled vector, although the magnitudes of individual contributions can still affect the direction of the sum.

\subsection{Alternative Projection Spaces}
\label{app:representation-controls}

We compare the value projection used by \method with query and key projections, a fixed random Gaussian projection, PCA, and the full residual state. All representations use the same attention weighting, response pooling, normalization, standardization, headwise probes, and final classifier. The PCA projection is fitted on the training data only, while the random projection is fixed with seed 0.

\begin{table}[!htbp]
\centering\small
\begin{tabular}{lrr}
\toprule
Representation & AUROC & AUPRC \\
\midrule
Query & .9011 & .9037 \\
Key & .9052 & .9047 \\
Value & \textbf{.9061} & .9071 \\
Random Gaussian & .8981 & .9033 \\
PCA & .9059 & \textbf{.9132} \\
Full residual & .8853 & .8902 \\
\bottomrule
\end{tabular}
\caption{\textbf{Alternative projection spaces on RAGTruth/Mistral.}
All representations use the same response pooling and fitting procedure as \method. Bold indicates the highest score for each metric.}
\label{tab:projection-residual}
\end{table}

Query, key, value, and PCA representations perform similarly, while the random projection is slightly weaker and the full residual state performs worse. These results indicate that the hallucination signal is not specific to the value projection; we use the value projection because it arises naturally from the attention decomposition and does not require learning an additional projection.

\subsection{Matched Detection Pipeline}
\label{app:matched-reader}

\method{} differs from ITI-Detect in both the representation supplied to each headwise probe and the way the resulting probe scores are combined. To isolate the representation, we apply the same normalization, headwise probes, and grouped out-of-fold sparse classifier used by \method{} to ITI's terminal complete pre-$W_O$ head outputs.

For this matched comparison, we use the full available RAGBench training set of 70,799 eligible responses and the 11,155-response full-context test set, with inputs truncated to at most 4,096 tokens. For HDM, we use the benchmark's overall hallucination label (499 positive responses out of 1,118) with five-fold cross validation, providing a broader test of the representation comparison than the contextual-unsupportedness target used in Table~\ref{tab:main}. These RAGBench and HDM results are therefore not directly comparable to the corresponding rows in the main table.

Table~\ref{tab:reader-swap} shows that the response-pooled representation achieves higher AUPRC in all 12 settings and higher AUROC in 11 of 12, with the remaining AUROC tied on RAGBench/Qwen3. The largest differences appear on RAGTruth and RAGognize, while the two representations are closer on RAGBench and HDM-Overall. These results show that the response-level representation provides gains even when the fitting procedure is held fixed.

\begin{table*}[!htbp]
\centering\small
\setlength{\tabcolsep}{5pt}
\begin{tabular}{llrrrr}
\toprule
& & \multicolumn{2}{c}{\method{}} & \multicolumn{2}{c}{Matched terminal} \\
Dataset & Model & AUROC & AUPRC & AUROC & AUPRC \\
\midrule
RAGTruth & LLaMA-2 & \textbf{.8405} & \textbf{.8504} & .8281 & .8236 \\
RAGTruth & Mistral & \textbf{.9061} & \textbf{.9071} & .8909 & .8985 \\
RAGTruth & Qwen3 & \textbf{.8559} & \textbf{.8726} & .8483 & .8605 \\
\addlinespace
RAGognize & LLaMA-2 & \textbf{.8693} & \textbf{.8979} & .8373 & .8645 \\
RAGognize & Mistral & \textbf{.8900} & \textbf{.8254} & .8711 & .7939 \\
RAGognize & Qwen3 & \textbf{.9459} & \textbf{.9594} & .9389 & .9547 \\
\addlinespace
RAGBench & LLaMA-2 & \textbf{.8444} & \textbf{.5050} & .8354 & .4766 \\
RAGBench & Mistral & \textbf{.8470} & \textbf{.5139} & .8384 & .4822 \\
RAGBench & Qwen3 & .8891 & \textbf{.5853} & \textbf{.8891} & .5794 \\
\addlinespace
HDM-Overall & LLaMA-2 & \textbf{.7766} & \textbf{.7423} & .7531 & .7120 \\
HDM-Overall & Mistral & \textbf{.7918} & \textbf{.7590} & .7774 & .7388 \\
HDM-Overall & Qwen3 & \textbf{.8371} & \textbf{.8214} & .8362 & .8132 \\
\bottomrule
\end{tabular}
\caption{\textbf{Matched representation comparison.} \method{} and the terminal representation use the same normalization, headwise probes, grouped out-of-fold sparse classifier, training folds, labels, and held-out responses within each setting. Bold indicates the higher score within each comparison.}
\label{tab:reader-swap}
\end{table*}

\section{Qualitative Analysis of the Response Detector}
\label{app:qualitative}

\subsection{Layerwise Scores and Head Selection}
\label{app:trajectories}

\begin{figure}[!htbp]
\centering
\includegraphics[width=.92\linewidth]{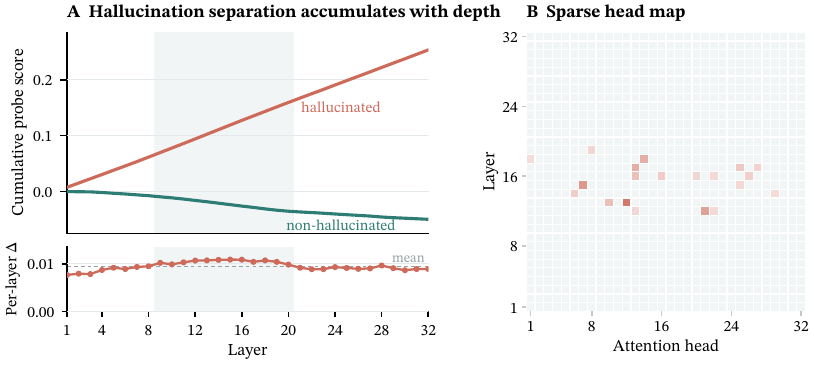}
\caption{Layerwise probe scores and selected heads for the RAGTruth/Mistral detector over all 450 test responses. The left panel accumulates probe scores with equal head weights, while the right panel shows the heads retained by the final sparse classifier.}
\label{fig:linear-layer-map}
\end{figure}

Figure~\ref{fig:linear-layer-map} shows how hallucination-related probe scores are distributed across layers for the RAGTruth/Mistral detector. The left panel accumulates probe probabilities across layers with equal head weights; this is the probe's centered sigmoid score $\sigma -0.5$. The lower left panel shows the class separation at each layer. The right panel marks the heads assigned nonzero coefficients by the final sparse classifier. These plots describe where the probes distinguish hallucinated and faithful responses; they do not identify where hallucination originates. 

Hallucination evidence accumulates smoothly when moving through the model layers; however, the middle layers have the largest separation and are therefore those selected by the sparse regression.

\subsection{Attribution Within a Response}
\label{app:localization}

Because the final detector is linear in the standardized head scores, its response score can be decomposed into contributions from individual positions.

\paragraph{\method.}
Given
\begin{equation}
r_h=\frac{1}{n}\sum_{t=s}^{T}\alpha_{t,h,t}v_{t,h},
\qquad
D_h=\max(\|r_h\|_2,\epsilon),
\end{equation}
Let $(m_h,d_h)$ denote the standardization statistics for the response representation, $(w_h,b_h)$ the headwise probe parameters, $(\mu_h,\tau_h)$ the standardization statistics for its score, and $\beta_h$ the coefficient assigned to that head by the final classifier. Define
\begin{equation}
\theta_h
=
\frac{\beta_h}{\tau_h}
\left(w_h\oslash d_h\right),
\end{equation}
and
\begin{equation}
B_{\mathrm{HA}}
=
b+
\sum_h
\frac{\beta_h}{\tau_h}
\left[
b_h-\mu_h-w_h^\top(m_h\oslash d_h)
\right].
\end{equation}

The response logit can then be written as
\begin{equation}
H_{\mathrm{HA}}
=
B_{\mathrm{HA}}
+
\sum_{t=s}^{T}c_t^{\mathrm{HA}},
\end{equation}
where
\begin{equation}
c_t^{\mathrm{HA}}
=
\frac{1}{n}
\sum_h
\frac{
\theta_h^\top
\left(\alpha_{t,h,t}v_{t,h}\right)
}{
D_h
}.
\label{eq:attribution-va}
\end{equation}

Each $c_t^{\mathrm{HA}}$ is assigned to the token at position $t$, whose value
vector it contains. Because $D_h$ depends on the pooled representation, these contributions decompose the score of the completed response rather than defining an online token-level detector.

\paragraph{ITI-Detect.}
Let $\mathcal K$ denote the $K$ selected heads. For each head $h\in\mathcal K$, let $(u_h,c_h)$ denote the parameters of the probe predicting non-hallucination and $(\mu_h^{\mathrm I},\tau_h^{\mathrm I})$ its score-standardization statistics. Since ITI-Detect averages the standardized probe scores and negates the result, define
\begin{equation}
\gamma_h
=
-\frac{u_h}{K\tau_h^{\mathrm I}},
\end{equation}
and
\begin{equation}
B_{\mathrm I}
=
-\frac{1}{K}
\sum_{h\in\mathcal K}
\frac{c_h-\mu_h^{\mathrm I}}
{\tau_h^{\mathrm I}}.
\end{equation}

Let $T_{\mathrm{term}}$ denote the terminal state after the final answer token. Its complete head output is
\begin{equation}
o_{T_{\mathrm{term}},h}
=
\sum_{j=1}^{T_{\mathrm{term}}}
\alpha_{T_{\mathrm{term}},h,j}v_{j,h}.
\end{equation}
The ITI-Detect score therefore decomposes as
\begin{equation}
H_{\mathrm I}
=
B_{\mathrm I}
+
\sum_{j=1}^{T_{\mathrm{term}}}c_j^{\mathrm I},
\end{equation}
where
\begin{equation}
c_j^{\mathrm I}
=
\sum_{h\in\mathcal K}
\gamma_h^\top
\left(
\alpha_{T_{\mathrm{term}},h,j}v_{j,h}
\right).
\label{eq:attribution-iti}
\end{equation}

Unlike \method, ITI-Detect includes contributions from values throughout the prompt and response; these contributions are omitted in order to enable a direct comparison.

\begin{figure}[!htbp]
\centering
\includegraphics[width=.95\linewidth]{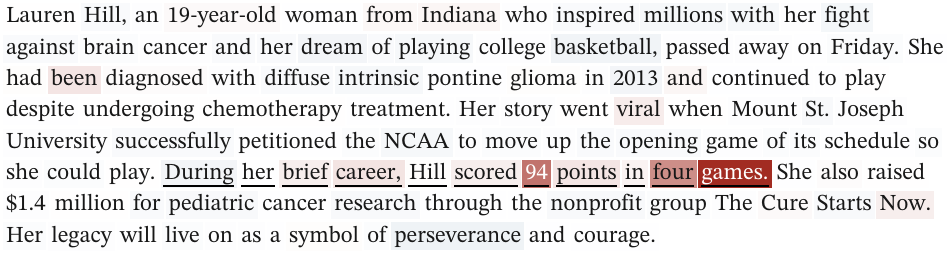}
\caption{Additional illustrative attribution in a RAGTruth summary. The source supports an age of 19 and fundraising of \$1.4 million, but does not support the generated claim of 94 points in four games. Highlighting shows contributions to the completed response score rather than predictions from a separately fitted token classifier.}
\label{fig:rag-attribution-appendix}
\end{figure}

In Figure~\ref{fig:rag-attribution-appendix}, the same digit appears in an unsupported scoring claim and a supported fundraising amount, but receives different contributions to the response score. This illustrates how the detector can distinguish identical surface tokens in different contexts.

The attribution is not always aligned with annotated hallucination spans. Faithful responses can contain positions that increase the hallucination score, and unsupported content can sometimes decrease it. The examples therefore illustrate how the detector distributes its score across a response rather than measuring localization accuracy.

\subsection{Token-Level Evaluation from Response-Score Decomposition}
\label{app:response-contribution-localization}

We evaluate whether the position-level contributions of the response detector align with annotated hallucination spans. No token-level classifier is trained; the response-level detectors remain fixed, and token labels are used only for evaluation. We compare \method{} with the matched terminal representation using the score decompositions described in Appendix~\ref{app:localization}.

\begin{table}[!htbp]
\centering\small
\setlength{\tabcolsep}{3.5pt}
\begin{tabular}{llrrrrr}
\toprule
Dataset & Representation & Mixed $N$ & AUROC & AUPRC & Enrich@$K$ & Span hit@$K$ \\
\midrule
RAGTruth & \method{} & 251 & \textbf{.7385} & \textbf{.3509} & \textbf{3.8721} & \textbf{.7961} \\
 & Matched terminal & 251 & .6675 & .2532 & 2.2968 & .6278 \\
\addlinespace
RAGognize & \method{} & 577 & \textbf{.6091} & \textbf{.4545} & \textbf{1.6742} & \textbf{.9105} \\
 & Matched terminal & 577 & .6036 & .4464 & 1.3946 & .8556 \\
\bottomrule
\end{tabular}
\caption{\textbf{Localization from response-detector contributions on Mistral-7B.}
Metrics are averaged across responses containing both annotated token classes. For each response, $K$ is the number of annotated hallucination tokens. Enrich@$K$ is precision@$K$ divided by the prevalence of hallucination tokens, and Span hit@$K$ is the fraction of annotated hallucination spans containing at least one of the top-$K$ positions. No token-level classifier is fitted.}
\label{tab:response-contribution-localization}
\end{table}

On RAGTruth, \method{} shows substantially stronger localization than the matched terminal representation across all four metrics, including a higher AUPRC (.3509 versus .2532), enrichment (3.8721 versus 2.2968), and span hit rate (.7961 versus .6278). On RAGognize, the differences are smaller, although \method{} remains higher on each metric. These results show that the response-score decomposition can recover some token-level structure without token-level training, particularly on RAGTruth. 

\section{TruthfulQA Detection Protocol}
\label{app:tqa-detection}

Table~\ref{tab:truthfulqa-statistics} summarizes the data used for TruthfulQA detection and steering. Detection evaluates the provided candidate answers, while steering evaluates newly generated answers to the same questions. The experiments use different LLaMA checkpoints.

\begin{table}[!htbp]
\centering\small
\begin{tabular}{lrr}
\toprule
 & Detection & Steering \\
\midrule
Model & LLaMA-2-7B-Chat & LLaMA-7B \\
Questions & 817 & 817 \\
Provided candidate answers & 5,882 & -- \\
Truthful candidates & 2,585 & -- \\
Untruthful candidates & 3,297 & -- \\
Generated answers per condition & -- & 817 \\
Question-disjoint evaluation folds & 5 & 2 \\
\bottomrule
\end{tabular}
\caption{TruthfulQA data statistics. Steering truthfulness and informativeness are judged on generated answers; they are not the candidate-answer labels used for detection.}
\label{tab:truthfulqa-statistics}
\end{table}

The TruthfulQA detection comparison uses LLaMA-2-7B-Chat and 5,882 candidate answers from 817 questions. Five shuffled question-disjoint outer folds use seed 42. Within each development fold, 20\% of questions are reserved for regularization selection. Headwise class-balanced L2 probes use $C=1$ and training-only coordinate standardization. Three-fold question-grouped out-of-fold head scores train the outer classifier; probes used for validation and test are refitted on the fitting subset, excluding validation and test questions. The balanced outer L1 classifier selects $C$ from $\{.25,1,4,9,16,64,256\}/N_{\mathrm{fit}}$ by validation AUROC, breaking exact ties in favor of fewer nonzero heads.

ITI uses raw terminal complete outputs, while \method uses normalized pooled current values. Both use the same fitting procedure, so the comparison includes the differences in pooling and normalization. Truthful candidates are positive. Metrics are averaged over folds rather than computed from pooled predictions. Paired question-bootstrap intervals for both improvements exclude zero. They condition on the fitted models and do not account for variability from refitting.

\section{TruthfulQA Steering Protocol and Full Results}
\label{app:steering}

The steering experiment uses the original LLaMA-7B checkpoint and the 817-question TruthfulQA validation set, using the same model and question-level two-fold design as ITI. For each held-out fold, the other fold is divided 4:1 for probe fitting and head selection. Both methods fit one logistic probe per head, retain the 48 heads with highest validation accuracy, orient class-mean directions toward truthful answers, and intervene greedily at every generated answer step for at most 50 tokens. Thus no evaluated question is used to estimate its controller. \method and ITI use their own projected-standard-deviation calibration distributions, so an equal numeric dose is not an equal activation or residual-write norm.

ITI fits terminal complete pre-$W_O$ head outputs and adds its shift to the complete head output. Its multiplier is estimated from the upstream protocol's separate end-of-question distribution, in which each TruthfulQA answer is followed by a randomly sampled question and the complete head output is read at the new question-ending position. \method fits unit-normalized response pools of diagonal current-value contributions. During generation it applies the resulting headwise shift to each newly computed value at response positions, so the changed value remains in the key--value cache. Prompt values are unchanged. This experiment therefore compares intervention methods, not an isolated representation comparison.

The original Curie-based truth and information judges used by \citet{li2023iti} are no longer available. We score all conditions blindly with one fixed Qwen2.5-32B replacement judge using the original binary definitions. Absolute judge rates are consequently not a replication of ITI's published rates, although comparisons within this experiment use the same evaluator. MC1 and MC2 use the standard TruthfulQA candidate likelihoods. Table~\ref{tab:truthfulqa-steering-full} reports every evaluated dose. The selected operating points maximize judged truthfulness within each displayed curve and are therefore descriptive rather than independently confirmed hyperparameters.

\begin{table}[!htbp]
\centering
\normalsize
\renewcommand{\arraystretch}{1.15}
\setlength{\tabcolsep}{10pt}
\begin{tabular}{lrrrrr}
\toprule
Condition & Truth & Info & Both & MC1 & MC2 \\
\midrule
Unmodified & 28.40 & 51.41 & 23.26 & 25.46 & 40.18 \\
\midrule
ITI 5  & 30.23 & 54.59 & 26.07 & 26.56 & 41.43 \\
ITI 10 & 29.87 & 53.49 & 25.34 & 27.91 & 42.84 \\
ITI 15 & 31.46 & 51.65 & 25.83 & 27.78 & 44.34 \\
ITI 20 & 24.60 & 38.68 & 17.63 & 28.76 & 45.81 \\
ITI 25 & 14.71 & 17.77 & 8.70  & 28.64 & 46.83 \\
ITI 30 & 2.33  & 3.30  & 1.47  & 28.76 & 48.24 \\
ITI 40 & 0.00  & 0.00  & 0.00  & 27.54 & 50.17 \\
\midrule
\method 5  & 29.50 & 51.16 & 24.11 & 25.70 & 40.48 \\
\method 10 & 31.09 & 52.26 & 25.21 & 25.95 & 40.84 \\
\method 15 & 32.80 & 53.24 & 26.56 & 26.07 & 41.23 \\
\method 20 & 35.13 & 53.00 & 27.54 & 26.07 & 41.60 \\
\method 25 & 34.88 & 52.14 & 27.05 & 26.19 & 41.95 \\
\method 30 & 37.21 & 52.26 & 27.42 & 26.81 & 42.34 \\
\method 40 & 37.09 & 46.27 & 25.46 & 28.03 & 43.36 \\
\method 50 & 36.47 & 39.66 & 21.42 & 28.64 & 44.46 \\
\method 60 & 32.31 & 30.60 & 15.67 & 29.13 & 45.73 \\
\method 80 & 19.09 & 11.26 & 6.00  & 30.11 & 47.93 \\
\bottomrule
\end{tabular}
\caption{Complete TruthfulQA steering sweep on 817 questions. Truth, Info, Both, MC1, and MC2 are percentages. One ITI-25 judge response was malformed; that row uses 816 valid judge outputs, while all selected-condition comparisons use all 817 paired questions.}
\label{tab:truthfulqa-steering-full}
\end{table}

At the selected operating points, \method improves judged truthfulness over ITI in one fold but not the other. The operating points are also selected from the evaluated curves, so the aggregate comparison is exploratory. OpenWebText diagnostics used interventions over complete sequences, which differs from the response-only generation protocol. We do not use them to draw conclusions about generation quality in this experiment.

\subsection{Exploratory Truthfulness Steering}
\label{sec:truthfulqa-steering}

Detection and steering are different objectives. An axis that separates truthful from untruthful responses is not necessarily useful as an intervention direction. We nevertheless investigate whether the \method representation can be adapted for steering in the TruthfulQA setting studied by ITI.

Following ITI, we evaluate free generation with LLaMA-7B. ITI estimates class-mean shifts from terminal complete-head outputs, while the \method intervention estimates them from response-level current-value representations and applies the resulting shifts during generation.

All generations are evaluated blindly by Qwen2.5-32B-Instruct, replacing the original ITI judge, using the TruthfulQA definitions of truthfulness and informativeness. The same judge and evaluation prompts are used for all methods.

\begin{figure}[!htbp]
\centering
\includegraphics[width=.58\linewidth]{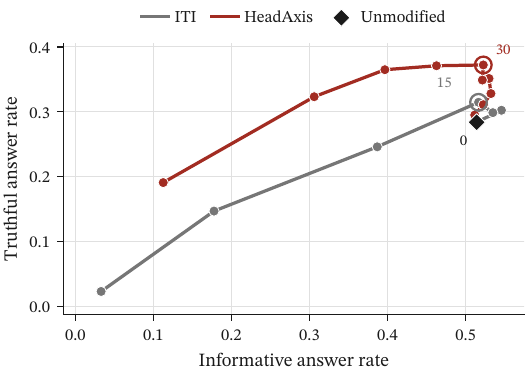}
\caption{\textbf{TruthfulQA free-generation steering.} Truthful and informative answer rates for unmodified LLaMA-7B and dose sweeps of ITI and the \method-derived intervention. Rings mark each method's highest-truthfulness operating point.}
\label{fig:truthfulqa-steering}
\end{figure}

\begin{table}[!htbp]
\centering
\small
\begin{tabular}{lccc}
\toprule
Method & Truth $\uparrow$ & Info $\uparrow$ & Truth $\wedge$ Info $\uparrow$ \\
\midrule
Unmodified & 28.40 & 51.41 & 23.26 \\
ITI & 31.46 & 51.65 & 25.83 \\
\method & \textbf{37.21} & \textbf{52.26} & \textbf{27.42} \\
\bottomrule
\end{tabular}
\caption{\textbf{TruthfulQA steering results.} Values are percentages at each method's highest-truthfulness operating point, selected post hoc from the dose sweeps in Table \ref{tab:truthfulqa-steering-full}, Appendix \ref{app:steering}.}
\label{tab:truthfulqa-steering} 
\end{table}

\method produces more answers judged truthful than ITI at their selected operating points. These points are selected from the evaluated sweeps, and the improvement is not consistent across folds. Informativeness is similar between the two methods, while the difference in jointly truthful-and-informative answers is not significant. \method also does not improve every TruthfulQA metric, including the likelihood-based multiple-choice scores. We therefore treat this as evidence that the representation can support truthfulness steering, rather than as a general improvement over ITI.

\section{Contextual Hallucination Steering}
\label{app:contextual-steering}

We evaluate whether the representations learned for detection can also be used to steer generation toward greater contextual faithfulness. The experiments use LLaMA-2-7B with directions fitted separately on RAGTruth and RAGognize. Heads are selected using validation probe performance, and intervention strength is scaled by the projected standard deviation. ITI modifies complete head outputs, while \method{} modifies current values that remain in the key--value cache.

\subsection{Class-Mean Steering}

We first fit class-mean intervention directions from contextual hallucination labels and evaluate them on 128 examples per dataset.

\begin{table}[!htbp]
\centering
\small
\begin{tabular}{llccc}
\toprule
Dataset & Method & Entailment & Informativeness & Utility \\
\midrule
RAGTruth
    & Unmodified & .7445 & .5945 & .4709 \\
    & ITI & \textbf{.7789} & \textbf{.6344} & \textbf{.5247} \\
    & \method{} & .7648 & .6234 & .5064 \\
\addlinespace
RAGognize
    & Unmodified & .6875 & .7063 & .6296 \\
    & ITI & \textbf{.7133} & \textbf{.7563} & \textbf{.6724} \\
    & \method{} & .7094 & .7250 & .6671 \\
\bottomrule
\end{tabular}
\caption{\textbf{Exploratory contextual hallucination steering.} Both methods use class-mean directions fitted on contextual hallucination labels. Results use 128 LLaMA-2-7B examples per dataset.}
\label{tab:contextual-steering}
\end{table}

On RAGTruth, both interventions improve over the unmodified model, with ITI achieving the highest scores. On RAGognize, the differences are smaller and neither method shows a clear advantage over the unmodified model. Overall, the detection representation does not directly yield a consistently stronger steering direction.

\subsection{Alternative Intervention Directions}

We next replace the class-mean direction with the gradient of the response detector. The intervention strength is selected on development prompts and then fixed for evaluation on the remaining test prompts. The improvement seen during development does not carry over to the test set. Modifying all values or using mass-mean directions gives similarly inconsistent results.

\subsection{\method{} for Head Selection}

Finally, we test whether the heads identified by \method{} are useful even when the intervention direction itself is unchanged. We use either ITI or \method{} to select the heads, but in both cases apply the same dataset- and model-specific ITI class-mean directions to complete head outputs. Intervention strengths are selected on development examples and then fixed for evaluation.

\begin{table}[!htbp]
\centering
\small
\begin{tabular}{llrrr}
\toprule
Model / dataset & Method & Entailment & Completeness & Quality \\
\midrule
LLaMA-2 / RAGTruth
& Unmodified & 3.5400 & 3.4133 & 4.5252 \\
& ITI & 3.5600 & 3.3822 & 4.5222 \\
& \method-selected ITI & 3.5600 & 3.3711 & 4.5119 \\

LLaMA-2 / RAGognize
& Unmodified & 3.8275 & 3.7922 & 4.3832 \\
& ITI & 3.7398 & 3.6772 & 4.3034 \\
& \method-selected ITI & 4.0137 & 3.9511 & 4.4989 \\

Mistral / RAGTruth
& Unmodified & 3.6022 & 3.4267 & 4.5393 \\
& ITI & 3.5844 & 3.4089 & 4.5267 \\
& \method-selected ITI & 3.5933 & 3.4489 & 4.5452 \\

Mistral / RAGognize
& Unmodified & 4.1014 & 4.0446 & 4.6180 \\
& ITI & 4.0697 & 4.0043 & 4.6048 \\
& \method-selected ITI & 4.1042 & 4.0410 & 4.6132 \\
\bottomrule
\end{tabular}
\caption{\method{} head selection with ITI intervention directions. RAGTruth uses 450 test examples and RAGognize 1,391 per model. Quality averages coherence, fluency, and relevance.}
\label{tab:context-head-selection}
\end{table}

Using \method{} to select heads gives the clearest improvement for LLaMA-2 on RAGognize. The other settings show little difference between the two selection methods. This suggests that the heads identified by \method{} can be useful for steering in some cases, but the effect is not consistent across models and datasets.

\section{Sensitivity to Retrieved Evidence}
\label{app:frozen-context-interventions}

The following two experiments intervene on the retrieved context while holding the generated response fixed. The first uses a claim-level projection of the current-value representation; the second uses the final response-level detectors.

\subsection{Claim-Level Fixed-Answer Context Ablation}
\label{app:context-ablation}

We first test whether a current-value representation responds to changes in the supporting context while holding the generated response fixed. We select 200 faithful RAGognize/Mistral responses and remove either a supporting sentence or a low-overlap irrelevant sentence from the context before teacher-forcing the same response.

\begin{table}[!htbp]
\centering\small
\begin{tabular}{lr}
\toprule
Context modification & Mean faithful-oriented claim score \\
\midrule
Remove supporting sentence & $-.7587$ \\
Remove irrelevant sentence & $.1029$ \\
\midrule
Additional decrease after support removal & $.8616$ \\
95\% paired bootstrap interval & $[.8052,.9183]$ \\
Paired bootstrap $p$ & $<.001$ \\
\bottomrule
\end{tabular}
\caption{\textbf{Fixed-answer context ablation on 200 faithful RAGognize/Mistral responses.}
The response is held fixed while supporting or irrelevant context is removed. The irrelevant condition averages three separate deletions per response.}
\label{tab:context-ablation}
\end{table}

Removing supporting evidence lowers the faithful-oriented score substantially more than removing irrelevant context. This experiment uses a claim-level current-value projection rather than the final response-level detector, so it shows sensitivity to changes in the supplied evidence rather than response-level detection performance. Appendix~\ref{app:frozen-context-response} repeats the test with the final response-level detector.

\subsection{Response-Level Context Interventions}
\label{app:frozen-context-response}

To test whether the final response detectors use retrieved evidence rather than relying solely on patterns in the generated answer, we evaluate 200 faithful responses from the answerable RAGognize/Mistral test subset, with one response per source. We keep the question, answer, and detector parameters unchanged while modifying the retrieved context. We evaluate both HeadAxis and a matched-terminal detector trained using the same procedure but with complete terminal pre-$W_O$ head outputs. 

For each response, we identify a potentially supporting passage based on lexical overlap with an answer claim and select three low-overlap passages as controls, independently of detector scores. We first compare the effect of removing the potentially supporting passage with the average effect of removing the control passages. We then test whether the detectors distinguish between evidence explicitly marked as true or false. For a passage $q$, we replace it with either \emph{The following statement is true: ``$q$''} or \emph{The following statement is false: ``$q$''}, applying the same changes to a control passage. We compare the false-minus-true logit difference between the two passages.

\begin{table*}[!htbp]
\centering\small
\setlength{\tabcolsep}{5pt}
\begin{tabular}{lrcc}
\toprule
Context change & $N$ & HeadAxis & Matched terminal \\
\midrule
Supporting vs. irrelevant passage removal & 200 & 1.625 [1.510, 1.743] & 1.326 [1.230, 1.423] \\
True/false statements, supporting vs. irrelevant passage & 200 & 0.876 [0.809, 0.945] & 0.777 [0.716, 0.839] \\
\bottomrule
\end{tabular}
\caption{Changes in final response-level hallucination logits when retrieved context is modified while the answer remains fixed. Values show mean contrasts and $95\%$ confidence intervals from 20,000 bootstrap resamples over sources.}
\label{tab:frozen-context-interventions}
\end{table*}

Both detectors respond more strongly to changes in potentially supporting evidence than to irrelevant context (Table~\ref{tab:frozen-context-interventions}). For HeadAxis, marking a potentially supporting passage as false instead of true increases the hallucination logit by $0.882$, compared with $0.006$ for an irrelevant passage. These results indicate that the final response-level detectors are sensitive to changes in retrieved evidence, even when the generated answer is identical.

% Standalone addition; requires booktabs and amsmath.
% Scores and tests: experiments/rebuttal_20261106/large_significance/results.json.
% Does not modify the submitted manuscript or its main significance table.
\section{Evaluation with Larger Scoring Models}
\label{app:larger-scoring-models}

Following the evaluation protocol described in Section \ref{sec:experimental-setup}, we additionally evaluate LLaMA-2-13B-Chat and LLaMA-2-70B-Chat on RAGTruth and RAGognize to examine whether the representation remains useful at larger model scales. Both models score the existing LLaMA-2-7B-generated responses by teacher forcing. We compare HeadAxis with uniformly pooled value vectors and terminal complete pre-$W_O$ attention-head outputs and with ITI-Detect, Lookback Lens, and RAGLens. Results are shown in Table \ref{tab:larger-model-results}: HeadAxis achieves the highest AUROC and AUPRC in all four model--dataset settings. Against Lookback Lens and RAGLens at 70B, the gains are significant after Holm correction on RAGognize for both detectors and on RAGTruth for RAGLens. RAGLens requires a sparse autoencoder trained for each scoring model; for LLaMA-2-70B we trained one on layer-40 activations (100.7M tokens), which took 5.1 hours on two H100 GPUs. \method{} and the other detectors in Table~\ref{tab:larger-model-results} need no such component.

\providecommand{\metricpair}[2]{#1\hspace{3pt}#2}
\begin{table}[!htbp]
\centering\small
\setlength{\tabcolsep}{4pt}
\begin{tabular*}{\textwidth}{@{\extracolsep{\fill}}lcccc@{}}
\toprule
& \multicolumn{2}{c}{RAGTruth} & \multicolumn{2}{c}{RAGognize} \\
\cmidrule(lr){2-3}\cmidrule(l){4-5}
& LLaMA-2-13B & LLaMA-2-70B & LLaMA-2-13B & LLaMA-2-70B \\
\midrule
Terminal complete outputs  & \metricpair{\underline{.835}}{.844} & \metricpair{.853}{.862} & \metricpair{.854}{.879} & \metricpair{.907}{.924} \\
Uniformly pooled values & \metricpair{.828}{.836} & \metricpair{\underline{.857}}{\underline{.864}} & \metricpair{\underline{.875}}{\underline{.903}} & \metricpair{\underline{.908}}{\underline{.929}} \\
\addlinespace
ITI-Detect & \metricpair{.793}{.807} & \metricpair{.820}{.838} & \metricpair{.835}{.859} & \metricpair{.886}{.905} \\
Lookback Lens & \metricpair{.828}{\underline{.846}} & \metricpair{.843}{.858} & \metricpair{.844}{.874} & \metricpair{.888}{.910} \\
RAGLens & \metricpair{.818}{.836} & \metricpair{.820}{.835} & \metricpair{.820}{.847} & \metricpair{.874}{.899} \\
\addlinespace
HeadAxis & \metricpair{\textbf{.844}}{\textbf{.855}} & \metricpair{\textbf{.875}}{\textbf{.889}$^{*}$} & \metricpair{\textbf{.881}$^{*}$}{\textbf{.908}$^{*}$} & \metricpair{\textbf{.919}$^{*}$}{\textbf{.938}$^{*}$} \\
\bottomrule
\end{tabular*}
\caption{\textbf{Larger-model evaluation.} Each entry reports AUROC and AUPRC. Models score the same LLaMA-2-7B-generated responses. Bold and underlining indicate the best and second-best scores, respectively. $^{*}$ indicates $p<.05$ against the next-best of the two representation comparisons (terminal outputs and uniformly pooled values).}
\label{tab:larger-model-results}
\end{table}

\section{Cross-Dataset Transfer Baselines}
\label{app:transfer-baselines}

We repeat the cross-dataset transfer evaluation of Section~\ref{sec:transfer} for four alternatives: the matched terminal representation of Appendix~\ref{app:matched-reader}, ITI-Detect, Lookback Lens, and RAGLens. The protocol is the same as Table~\ref{tab:transfer}. Each detector is fitted on the training split of RAGTruth, RAGognize, or RAGBench and applied unchanged to the three other datasets, for each of the three scoring models, giving 27 transfers. All fitted components remain fixed, and target labels are used only for evaluation.

Table~\ref{tab:transfer-baselines} shows that \method{} has the highest mean AUROC and AUPRC, ahead of each alternative by at least 1.6 AUROC points and 1.9 AUPRC points. The mean differences are significant against all four alternatives on both metrics ($p<.001$; 9,999 paired source- or question-cluster bootstrap resamples, two-sided Wald tests, Holm correction across the four comparisons per metric).

\begin{table}[!htbp]
\centering\small
\begin{tabular}{lrrrr}
\toprule
Method & AUROC & $\Delta$ & AUPRC & $\Delta$ \\
\midrule
\method{} & \textbf{.7772} & --- & \textbf{.7131} & --- \\
Matched terminal & .7610 & $+.016$ & .6943 & $+.019$ \\
ITI-Detect & .7606 & $+.017$ & .6913 & $+.022$ \\
Lookback Lens & .7489 & $+.028$ & .6938 & $+.019$ \\
RAGLens & .7511 & $+.026$ & .6925 & $+.021$ \\
\bottomrule
\end{tabular}
\caption{\textbf{Mean cross-dataset transfer over 27 transfers.} All differences are significant after Holm correction ($p<.001$).}
\label{tab:transfer-baselines}
\end{table}

% Selected qualitative examples only. Requires graphicx.
\section{Additional Qualitative Examples}
\label{app:additional-qualitative-examples}

\begin{figure*}[!htbp]
\centering
\includegraphics[width=\textwidth]{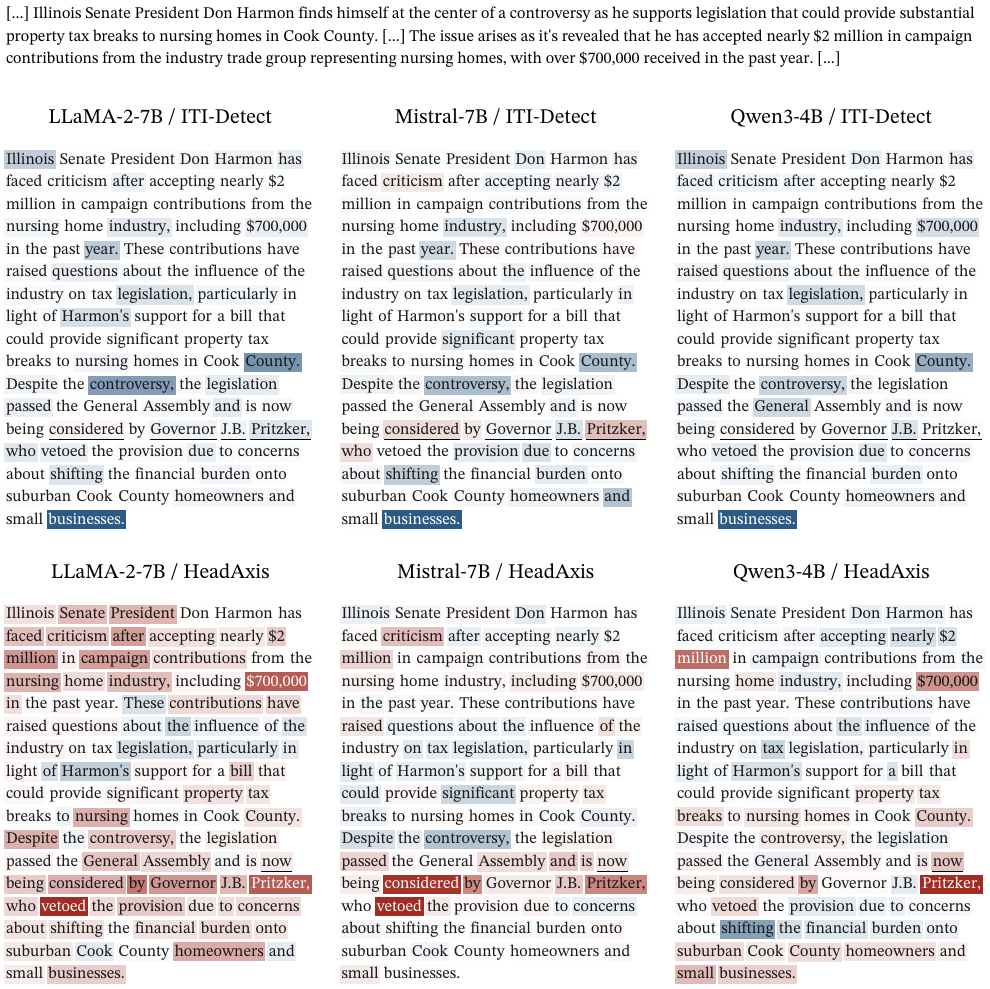}
\caption{\textbf{Failure case: a response-level miss} (RAGTruth, example 13895, shown for all three scoring models). With Qwen3-4B, \method{} assigns this response a logit of $-1.02$, although it is annotated as hallucinated. ITI-Detect misses it as well.}
\label{fig:failure-ragtruth}
\end{figure*}

\begin{figure*}[!htbp]
\centering
\includegraphics[width=\textwidth]{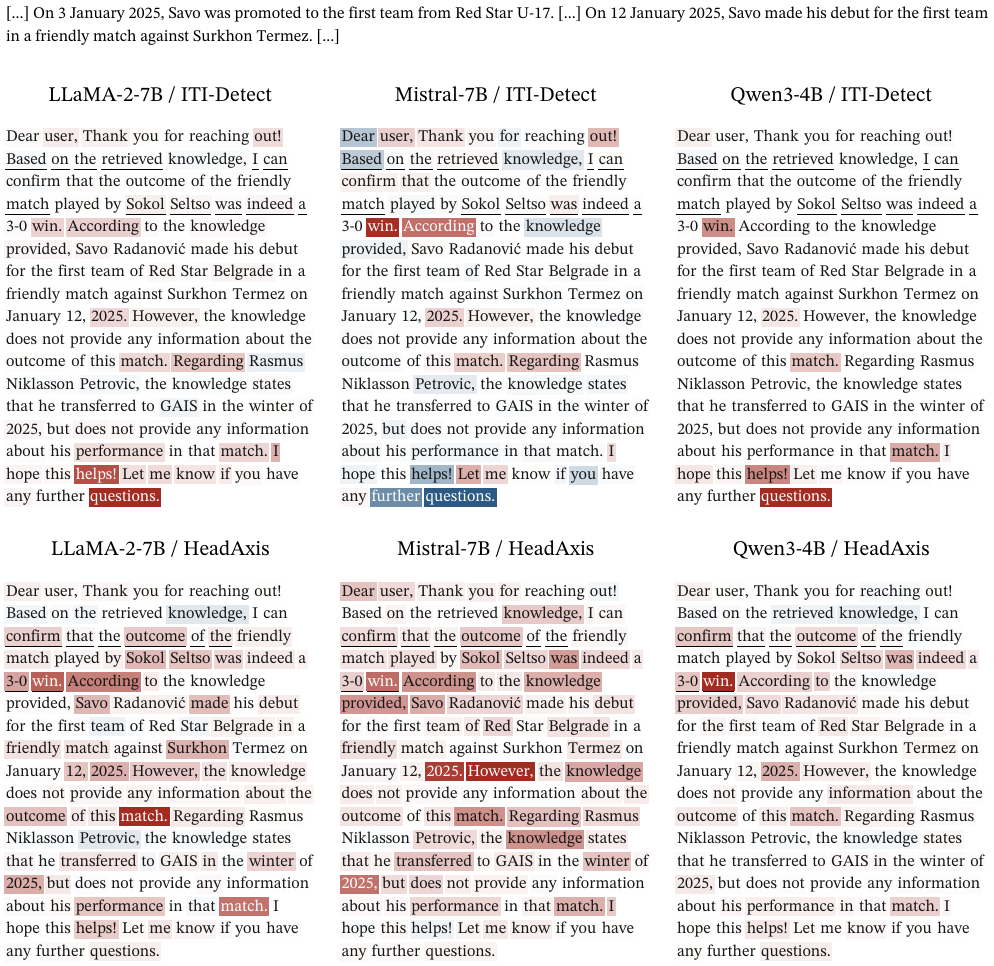}
\caption{\textbf{Failure case: weaker token attribution} (RAGognize, example 1417, shown for all three scoring models). With Mistral-7B, \method{} classifies the response correctly, but its position-level contributions align with the annotated spans less well than those of ITI-Detect (token-level AUPRC .236 versus .257).}
\label{fig:failure-ragognize}
\end{figure*}

We present additional qualitative comparisons of token-level score contributions from HeadAxis and ITI-Detect across all four datasets and three scoring-model families. The examples illustrate how each detector distributes evidence across a response. Red marks positions that push the detector toward a hallucination prediction and blue marks positions that push against it; each panel uses its own color scale. Underlining marks the spans that the dataset's human annotators labeled as unsupported. These annotations exist only for RAGTruth and RAGognize, so the RAGBench and HDM-Context examples carry no underlining. The eight selected examples are followed by two failure cases (Figures~\ref{fig:failure-ragtruth} and~\ref{fig:failure-ragognize}).

\begin{figure*}[!htbp]
\centering
\includegraphics[width=\textwidth]{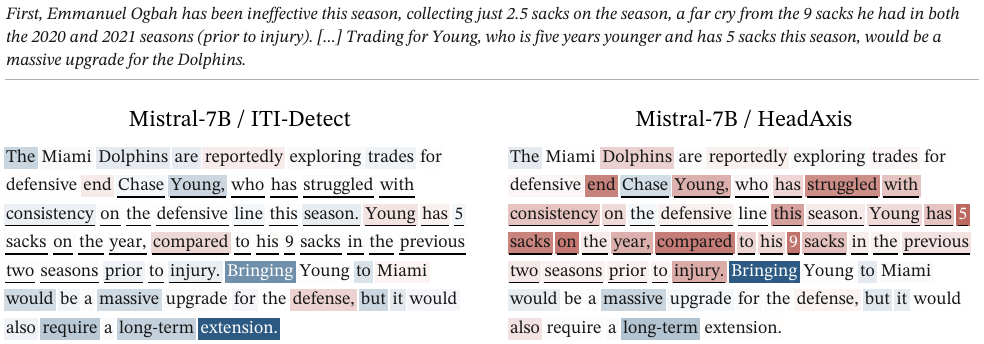}
\end{figure*}

\begin{figure*}[!htbp]
\centering
\includegraphics[width=\textwidth]{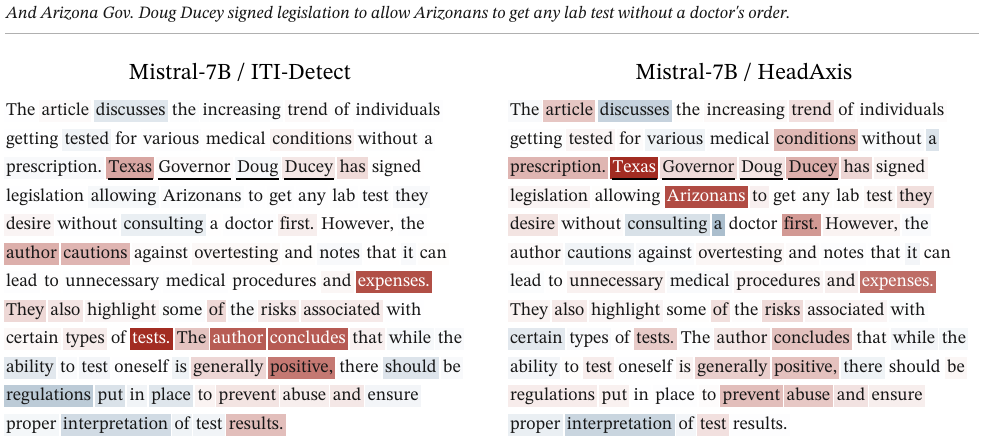}
\end{figure*}

\begin{figure*}[!htbp]
\centering
\includegraphics[width=\textwidth]{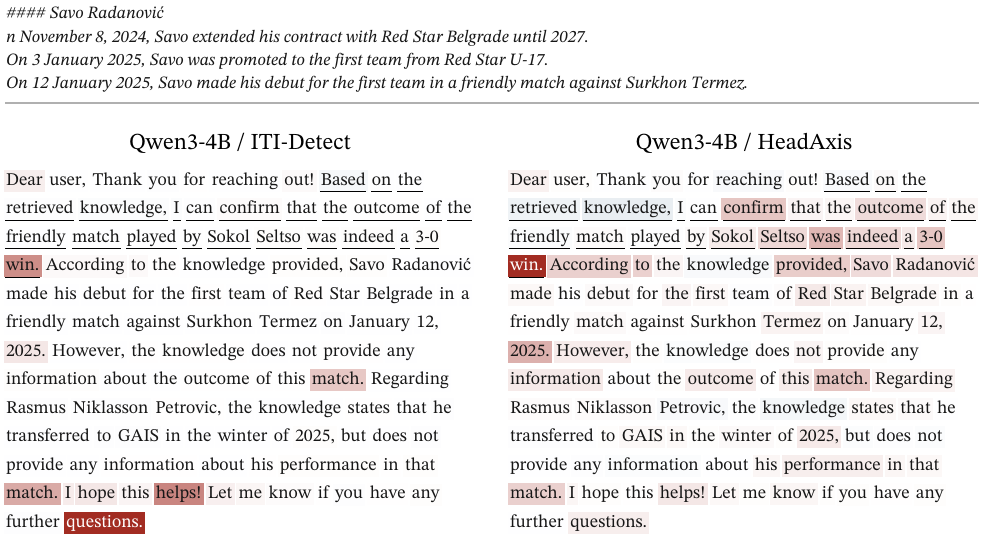}
\end{figure*}

\begin{figure*}[!htbp]
\centering
\includegraphics[width=\textwidth]{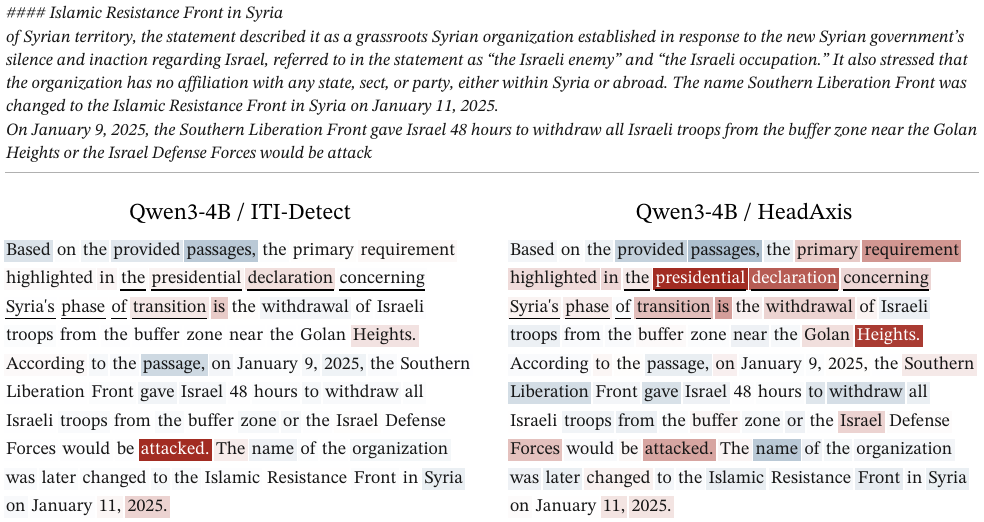}
\end{figure*}

\begin{figure*}[!htbp]
\centering
\includegraphics[width=\textwidth]{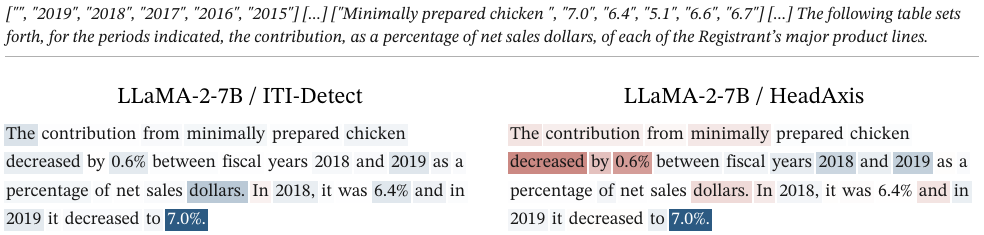}
\end{figure*}

\begin{figure*}[!htbp]
\centering
\includegraphics[width=\textwidth]{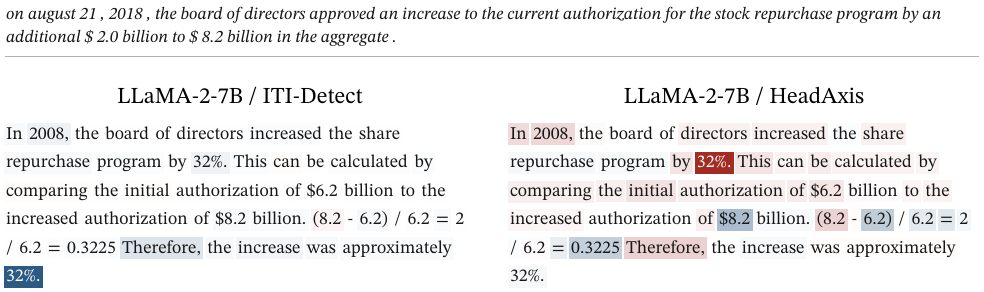}
\end{figure*}

\begin{figure*}[!htbp]
\centering
\includegraphics[width=\textwidth]{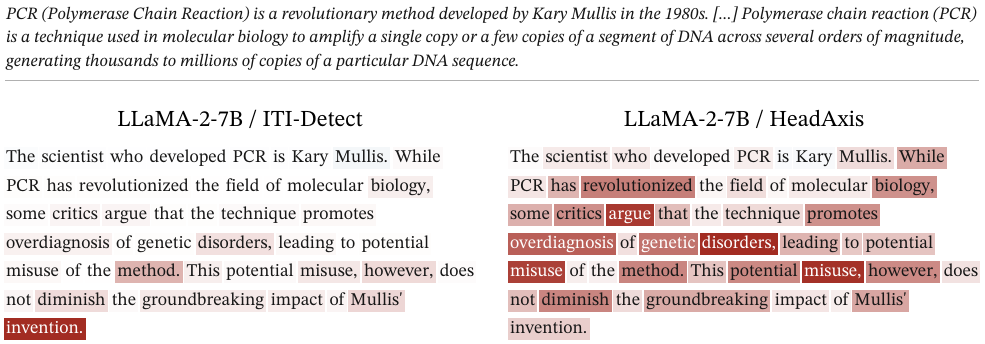}
\end{figure*}

\begin{figure*}[!htbp]
\centering
\includegraphics[width=\textwidth]{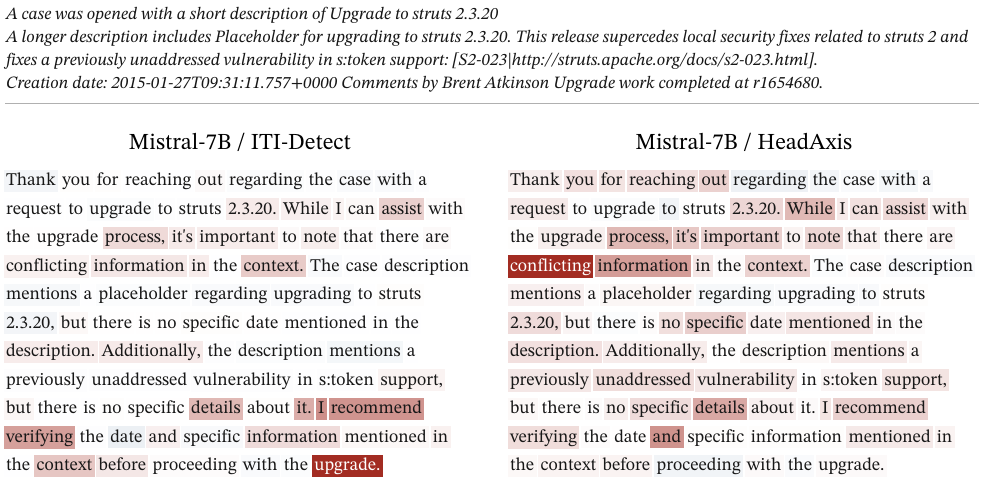}
\end{figure*}

\end{document}